\documentclass[11pt]{article}

\usepackage{tcolorbox}

\usepackage[final]{acl}
\usepackage{microtype}
\usepackage{multirow}
\usepackage{times}
\usepackage{latexsym}

\let\AraCuisineSavedBegin\begin
\let\AraCuisineSavedEnd\end

\usepackage{arabtex}
\usepackage{utf8}
\setcode{utf8}

\let\begin\AraCuisineSavedBegin
\let\end\AraCuisineSavedEnd

\renewcommand{\endabstract}{\unskip\end{list}}

\usepackage{todonotes}
\usepackage{stfloats}
\usepackage[T1]{fontenc}

\usepackage[utf8]{inputenc}

\usepackage{inconsolata}

\usepackage{graphicx}
\usepackage{epstopdf} 
\usepackage{booktabs, array, makecell}
\usepackage[table]{xcolor}
\usepackage{pifont}

\usepackage{stmaryrd}
\usepackage{nicefrac}
\usepackage{siunitx}

\usepackage{algorithm}

\usepackage{algorithmicx}
\usepackage{algpseudocode}
\usepackage{placeins}
\usepackage{makecell}
\usepackage{threeparttable}
\usepackage{tabularx}
\usepackage{longtable}
\usepackage{arydshln}
\usepackage{colortbl}
\usepackage{color, colortbl}
\usepackage{adjustbox}
\usepackage{tablefootnote}
\usepackage{subcaption}
\usepackage{float}
\usepackage{booktabs}

\usepackage{tabularx}

\usepackage{array}
\usepackage{setspace}

\usepackage{wrapfig}
\usepackage{pdflscape}

\usepackage{lipsum}
\usepackage{soul}
\usepackage[normalem]{ulem}

\usepackage{fvextra} 
\usepackage{csquotes}
\usepackage{xspace}

\usepackage{enumitem}

\usepackage[frozencache,cachedir=.]{minted}

\usepackage{url}
\usepackage{xurl}
\usepackage{thmtools}
\usepackage{comment}
\usepackage{todonotes}
\usepackage{fontawesome5}

\usepackage{textcomp}
\usepackage{newunicodechar}

\usepackage[english]{babel}

\usepackage{pifont}

\newcommand{\cmark}{\textcolor{green!60!black}{\ding{51}}} 
\newcommand{\xmark}{\textcolor{red}{\ding{55}}}            
\newcommand{\pmark}{\textcolor{orange!80!black}{$\triangle$}} 

\title{\textsc{AraCuisine}: Culturally Grounded Instruction-Tuning\\ and Benchmarking for Arabic Culinary Reasoning}

\author{
  Abed Alhakim Freihat\textsuperscript{1} \quad
  Younes Samih\textsuperscript{2} \quad
  Sarfraz Ahmad\textsuperscript{1} \quad
  \\\bf
  Mostafa Awad\textsuperscript{1} \quad
  Mohamed Anwar\textsuperscript{1} \quad
  Farah Atif\textsuperscript{1}
  \\\bf
  Momina Ahsan\textsuperscript{1} \quad
  George Ibrahim\textsuperscript{1} \quad
  Fajri Koto\textsuperscript{1} \quad
  Preslav Nakov\textsuperscript{1}
  \\
  \textsuperscript{1}Mohamed bin Zayed University of Artificial Intelligence \\
  \textsuperscript{2}IBM Research AI  \\
\parbox{\linewidth}{\centering
\texttt{\{abdelhakim.freihat, preslav.nakov\}@mbzuai.ac.ae} \\[0.3em]
\faDatabase\ \href{https://huggingface.co/datasets/MBZUAI/AraCuisine}{\textsc{AraCuisine}}
\quad
\faGithub\ \href{https://github.com/mbzuai-nlp/arabic-cuisine}{Code}
}
}

\begin{document}

\maketitle

\begin{abstract}
An Arabic recipe can tell us more than how to cook a dish. Its name, ingredients, and preparation steps can offer clues to where it comes from and whether it meets dietary or religious requirements. Yet, few resources are available for training and evaluating models to understand cuisine. To bridge this gap, we introduce \textsc{AraCuisine}, which consists of an instruction-fine-tuning corpus (\textsc{AraCuisine-IFT}) and a benchmark (\textsc{AraCuisine-Bench}) for Arabic culinary reasoning. To build \textsc{AraCuisine-IFT}, we applied semantic normalization to 65K Arabic recipes, mapped ingredient names to canonical forms, and used symbolic rules to check constraints. We rewrote the instructions while preserving their task labels and supporting recipe evidence, obtaining 475K instruction--response pairs. We further created \textsc{AraCuisine-Bench}, which contains 1,532 human-validated questions, each with five answer choices, covering culinary facts, preparation steps, place of origin, as well as dietary and religious constraints. Our experiments show that fine-tuning on \textsc{AraCuisine-IFT} yields accuracy gains ranging from 2.43 to 9.22 percentage points across five models, over corresponding baselines. Our code, benchmark metadata, and evaluation scripts are freely available at \url{https://github.com/mbzuai-nlp/arabic-cuisine}.
\end{abstract}


\section{Introduction}
\label{sec:intro}

Food is more than ingredients or cooking steps. As \citet{mintz2002anthropology} note, food reflects cultural practice, social life, and historical change. In Arabic culinary content, a dish name, ingredient choice, or preparation method can indicate a region, occasion, or dietary constraint. For Arabic-centric Large Language Models (LLMs), reasoning over recipes requires more than parsing Arabic text. It has to connect recipe evidence with cultural and procedural knowledge specific to each dish and its region.

Recent work in Natural Language Processing (NLP) and LLM evaluation has treated food and drink as important proxies for culture, showing that food-related practices reveal culture-specific knowledge, norms, and assumptions, which are often missed by generic benchmarks \cite{adilazuarda2024towards}. Despite recent advances in Arabic-centric and multilingual LLMs, such as Jais~2, which targets Arabic language performance and cultural knowledge~\cite{anwar-etal-2026-jais}, and Jais~3, which supports Arabic instruction following and agentic tasks~\cite{ifm2026jais3introducingarabiccentric}, cultural grounding remains limited, especially in region-specific cultural contexts~\cite{alhassoun-etal-2025-saudi, alkautsar2026, altakrori2026, liang-etal-2026-aligning}. This limitation can lead to outputs that violate basic cultural or religious expectations. Consider a request for a fried-potato recipe for Eid al-Fitr. The choice of cooking fat matters because a recipe prepared with pork fat conflicts with Islamic dietary restrictions. Answering such a request requires connecting the occasion to the ingredients in the recipe and their dietary implications.

We identify two gaps. First, large-scale Arabic instruction-tuning data for culinary knowledge and execution remains limited with respect to ingredient analysis, cooking techniques, procedural reasoning, substitutions, and recipe adaptation under dietary, health, cultural, or religious constraints. Second, existing Arabic evaluation resources treat culture broadly \cite{naous-etal-2024-beer,naous-xu-2025-origin} or focus on narrow country-specific settings, leaving regional provenance, procedural norms, and constraint-sensitive culinary decision-making underrepresented \cite{ayash2025saudiculture,bacha2025investigating}. Thus, benchmarks provide limited evidence of LLM's culture-grounded reasoning about Arabic cuisine. Here, we introduce \textsc{AraCuisine}, a framework combining an Arabic instruction-tuning corpus with a human-validated benchmark for culinary knowledge and cultural reasoning.

\begin{table*}[!t]
\centering
\tiny
\setlength{\tabcolsep}{5pt}
\renewcommand{\arraystretch}{1.15}
\begin{tabular}{l l c c c c c c c}
\toprule
\textbf{Category} & \textbf{Dataset} & \textbf{Arabic} & \textbf{Pan-Arab} & \textbf{Cultural} & \textbf{Factual QA} & \textbf{Multimodal} & \textbf{Human} & \textbf{Scale} \\
\midrule
\multirow{3}{*}{\textbf{Cultural}}
& ASH~\cite{ash} & \xmark & \xmark & \cmark & \xmark & \xmark & \xmark & M \\
& CulturalRecipes~\cite{cao2024cultural} & \xmark & \xmark & \cmark & \xmark & \xmark & \xmark & M \\
& FMLAMA~\cite{zhou2024does} & \xmark & \xmark & \cmark & \pmark & \xmark & \xmark & L \\
\midrule
\multirow{3}{*}{\textbf{Arabic QA}}
& ~\cite{sadallah2025commonsense} & \cmark & \cmark & \cmark & \pmark & \xmark & \cmark & S \\
& AraDiCE~\cite{mousi2024aradice} & \cmark & \xmark & \cmark & \pmark & \xmark & \cmark & S \\
& SaudiCulture~\cite{ayash2025saudiculture} & \cmark & \xmark & \cmark & \pmark & \xmark & \cmark & S \\
\midrule
\multirow{4}{*}{\textbf{Multimodal}}
& WORLDCUISINES~\cite{liu2024worldcuisines} & \cmark & \xmark & \cmark & \xmark & \cmark & \xmark & L \\
& LLaVA-Chef~\cite{mohbat2024llava} & \xmark & \xmark & \cmark & \xmark & \cmark & \xmark & M \\
& MM-ReS~\cite{pan2020multi} & \xmark & \xmark & \pmark & \xmark & \cmark & \cmark & M \\
& Kitchen Gadgets~\cite{jerome2024kitchen} & \xmark & \xmark & \pmark & \xmark & \cmark & \xmark & S \\
\midrule
\multirow{2}{*}{\textbf{Recognition}}
& MEFood~\cite{ansari2023mefood} & \cmark & \pmark & \xmark & \xmark & \cmark & \cmark & L \\
& Dataset V2~\cite{qaraqe2020automatic} & \cmark & \pmark & \xmark & \xmark & \cmark & \cmark & S \\
\midrule
\multirow{3}{*}{\textbf{Other Arabic}}
& CAMEL-Bench~\cite{ghaboura2024camel} & \cmark & \pmark & \pmark & \xmark & \cmark & \cmark & M \\
& Peacock~\cite{nagoudi2024peacock} & \cmark & \pmark & \pmark & \xmark & \cmark & \cmark & M \\
& ~\cite{bacha2025investigating} & \cmark & \xmark & \cmark & \pmark & \xmark & \cmark & S \\
\midrule
\rowcolor{green!8}
& \textbf{ARACUISINE} & \textbf{\cmark} & \textbf{\cmark} & \textbf{\cmark} & \textbf{\cmark} & \xmark & \textbf{\cmark} & \textbf{M} \\
\bottomrule
\end{tabular}
\caption{Comparison of Arabic and cuisine-related benchmarks by coverage,
cultural scope, modality, human validation, and scale (S=small/M=medium/L=large).
Symbols: \cmark{} present, \xmark{} absent, $\triangle$ partial.
\textsc{AraCuisine} provides joint Arabic, pan-Arab, cultural, factual-QA,
and human-validated coverage in a recipe-grounded culinary setting.
\textbf{Arabic} indicates Arabic-language content in the resource,
\textbf{Pan-Arab} indicates coverage across multiple Arab countries or regions,
and \textbf{Human} indicates that people created, annotated, or validated
the evaluation items.}
\label{tab:our_benchmark_features}
\end{table*}
Our main contributions are as follows:
\begin{itemize}
    \item \textbf{\textsc{AraCuisine-Bench}} We introduce a new evaluation benchmark, which contains 1,532 human-validated five-choice questions across seven categories, covering recipe ingredients and procedures, geographic provenance, and dietary and religious~constraints.
    \item \textbf{\textsc{AraCuisine-IFT}} We develop an Instruction Fine-Tuning (IFT) dataset that contains over 475,000 instruction--response pairs derived from nearly 65,000 Arabic recipes. We normalize ingredient names, apply ingredient-based rules to generate compliance labels, and rewrite the resulting pairs while preserving their labels and recipe evidence.
    \item \textbf{Experiments} We demonstrate that fine-tuning on \textsc{AraCuisine-IFT} improves accuracy on \textsc{AraCuisine-Bench} for five Arabic-centric LLMs on the full benchmark (ranging from 2.43 to 9.22 points) and on a cultural subset.
\end{itemize}

\section{Related Work}

Previous work on understanding cuisine from a cultural perspective has largely centered on Western or global contexts. One prominent research direction focused on cultural reasoning in generation and translation. The \textsc{ASH} benchmark~\cite{ash} introduced authenticity and harmony as metrics for generative models in food-related cultural contexts.

\textsc{CulturalRecipes}~\cite{cao2024cultural} analyzed ingredient and style shifts in Mandarin--English translation.
More broadly, \textsc{FmLAMA}~\cite{zhou2024does} exposed strong Western bias in multilingual LLMs. For Arabic, benchmarks have begun to examine cultural knowledge and food-related reasoning.
\citet{sadallah2025commonsense} collected 724 food-related questions from 13 Arab countries as part of a broader benchmark for Arabic cultural commonsense reasoning, extending evaluation to Arabic culinary contexts. \citet{mousi2024aradice} developed a smaller set of dialectal and cultural Question--Answering (QA) tasks, and \citet{ayash2025saudiculture} introduced multiple-choice questions focused on Saudi cuisine. These resources provide important foundations for evaluating Arabic cultural knowledge.
Building on this work, recipe-based evaluation can examine how models apply cultural knowledge to concrete culinary tasks.

\citet{liang-etal-2026-aligning} used country-conditioned preference data to train and evaluate models on culturally appropriate behavior across Arab countries. \textsc{AraCuisine} focused on culinary reasoning, with questions derived from recipes that test ingredient knowledge, cooking procedures, regional provenance, and compliance with ingredient-based rules. In parallel, multimodal food research has increasingly integrated visual and textual signals, spanning multilingual QA over cuisine images~\cite{liu2024worldcuisines}, image--text recipe generation~\cite{mohbat2024llava}, and causally annotated cooking procedures~\cite{pan2020multi}.

In the Arabic context, \textsc{MEFood}~\cite{ansari2023mefood} and \textsc{Dataset V2}~\cite{qaraqe2020automatic} have advanced regional food recognition.
However, that line of work remains largely focused on visual tasks, leaving the cultural, historical, and religious dimensions of cuisine underexplored. Our work addresses this gap by evaluating knowledge-intensive cultural understanding beyond visual recognition. Yet, resources remain fragmented: broad Arabic visual question--answering benchmarks include food-related content but are not cuisine-specific, while regional efforts are often geographically narrow or modality-specific. \textsc{AraCuisine} bridges this gap with a recipe-grounded framework covering multiple Arab regions, question types, and culturally grounded reasoning dimensions, as summarized in Table~\ref{tab:our_benchmark_features}.

\section{Data Construction and Enrichment Pipeline}
\label{sec:data_construction}
\begin{figure*}[!t] 
    \centering
    \includegraphics[width=0.9\textwidth]{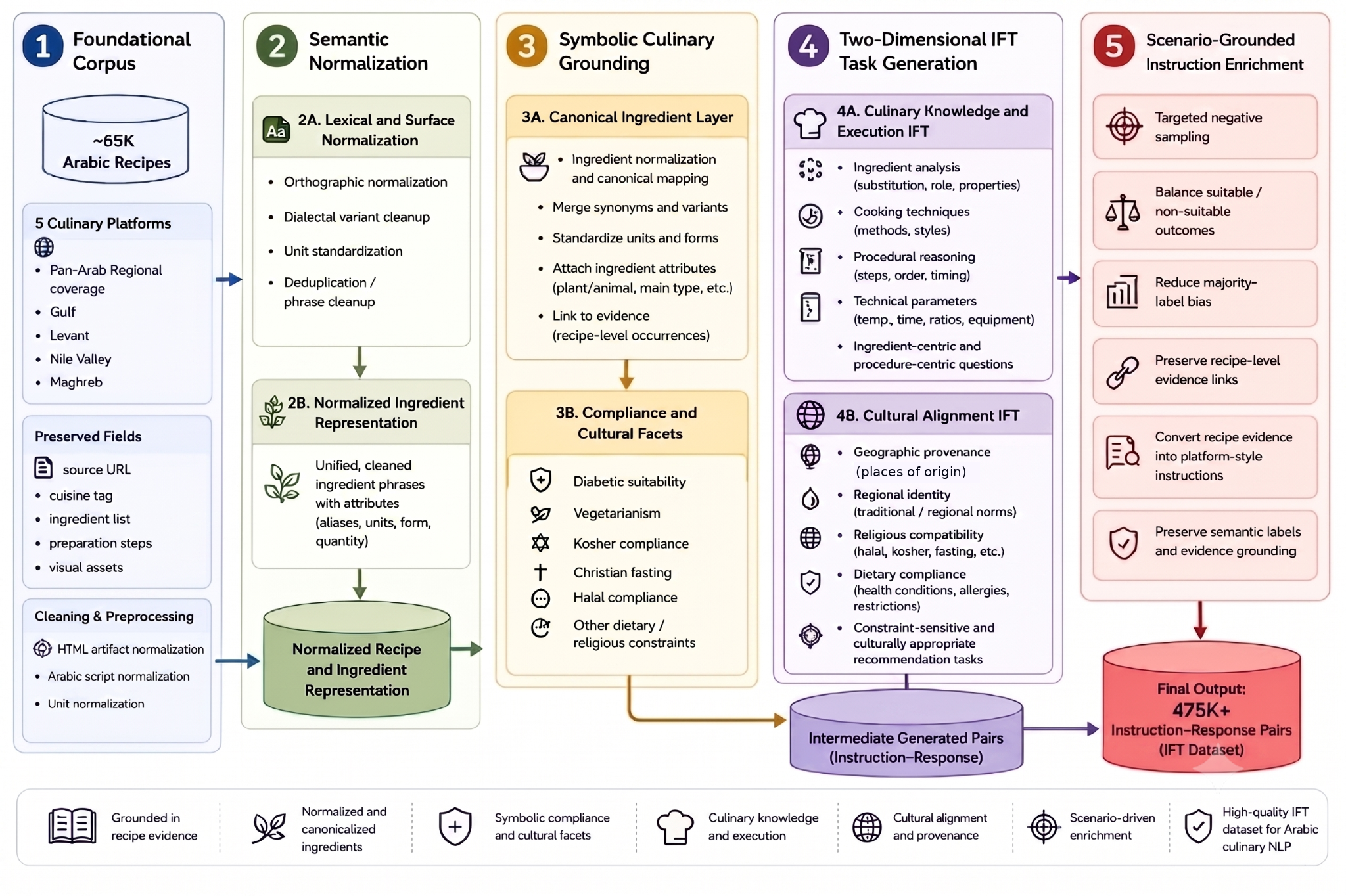}
    \caption{Overview of the \textsc{AraCuisine-IFT} pipeline: recipe evidence is normalized, grounded in symbolic facets, converted into instruction--response pairs, and enriched while preserving labels.}
    
    \label{fig:dataset_pipeline}
\end{figure*}

We construct our dataset for instruction fine-tuning (IFT), \textsc{AraCuisine-IFT}, using a multi-stage text processing pipeline that converts raw Arabic culinary recipes into instruction--response pairs based on recipe evidence, normalized ingredients, and symbolic constraint labels. Figure~\ref{fig:dataset_pipeline} gives more detail about the steps in our pipeline.

\subsection{Data Sources and Preprocessing}
    

We construct a corpus of approximately 65K Arabic recipes from five Arabic culinary platforms, selected for regional coverage, recipe volume, and availability of structured ingredients and preparation steps. The corpus covers major Arab culinary regions, including the Arabian Peninsula, the Levant, the Nile Valley, and the Maghreb. Recipes primarily use Modern Standard Arabic (MSA), with regional terms for dishes and ingredients. Regional diversity appeared mainly in cuisine metadata, dish names, ingredient terminology, and preparation traditions. We store the source URLs, the cuisine or the regional tags when available, the raw ingredients, and the preparation steps. We then remove HTML and boilerplate artifacts, normalize Arabic orthographic variation, and standardize measurements. We document additional source and preprocessing details in Appendix~\ref{sec:appendix_sourcing}.

\subsection{Semantic Normalization}
Arabic recipes use different spellings, inflections, and regional names for the same ingredient. We map these expressions to canonical ingredients while retaining modifiers such as preparation state, flavor, and brand. This yields a consistent representation while preserving relevant culinary detail.

These mappings support compliance labeling and instruction--response generation. 
Phrases like {\small \<دجاج مفروم>} (\textit{minced chicken}) and {\small \<دجاج منزوع العظم والجلد>} (\textit{boneless, skinless chicken}) map to {\small \<دجاج>} (\textit{chicken}), retaining modifiers.
Curated synonym links cover variants such as {\small \<فراخ>}--{\small \<دجاج>} (\textit{chicken}), {\small \<بندورة>}--{\small \<طماطم>} (\textit{tomato}), and {\small \<قرنبيط>}--{\small \<زهرة>}--{\small \<شفلور>} (\textit{cauliflower}). Spelling variants such as {\small \<آيس كريم>}, {\small \<أيس كريم>} and {\small \<ايسكريم>} normalize to {\small \<آيس كريم>} (\textit{ice cream}), while flavors remain modifiers.

Our normalization process has four stages. We first apply Arabic surface-form normalization, including diacritic removal, normalization of common letter variants, punctuation cleanup, and standardization of numbers and measurement units. We then separate quantities and preparation-state modifiers from ingredient identity. We generate candidate canonical mappings using exact normalized matching, substring and headword matching, token overlap, edit-distance similarity, and curated dialectal synonym links. We assign each candidate a confidence score based on agreement among these signals. We accept high-confidence mappings automatically, and we perform further validation for ambiguous or low-confidence cases.

The final mappings are validated by two experts with Arabic culinary and dialectal expertise, following the guidelines in Appendix~\ref{app:ingredient_validation_guidelines}. We target three main error types, including incorrect merges, missed dialectal synonyms, and cases in which surface similarity can hide meaningful culinary distinctions. These checks help preserve ingredient distinctions that affect downstream constraint reasoning and instruction-response generation tasks. The annotators reviewed the mappings independently, and we measured the inter-annotator agreement using Cohen's $\kappa$, yielding a score of 0.90. Applying this process maps the high-coverage portion of roughly 33K unique ingredient phrases into approximately 1,000 canonical ingredient classes. We leave rare, noisy, or source-specific phrases unmapped when they are not needed for downstream symbolic reasoning. We store the raw phrase, the normalized form, the canonical ingredient, the quantities, the modifiers, the synonym source, and the mapping confidence, in order to preserve traceability to the recipe text. We further record preparation details in the modifiers, as the canonical ingredient names would otherwise lose this detail, e.g., steps such as chopping or deboning.

\subsection{IFT Task Generation}

We transformed the 65K-recipe corpus into \textsc{AraCuisine-IFT}, a large-scale IFT dataset with 475K instruction--response pairs. We generated the examples from structured metadata, we then cleaned the preparation steps, the canonical ingredient classes, and, where applicable, the symbolic compliance facets; yet, we made sure we preserved traceability to recipe evidence. For task generation, we followed two dimensions, as described below. 

The \textit{culinary knowledge and execution} dimension targets ingredient analysis, procedural execution, and technical parameters through tasks covering main ingredients and their roles, step summarization and continuation, cooking techniques, and recipe-specific times, serving sizes, texture cues, and temperature.

The \textit{cultural alignment} dimension targets geographic provenance, regional identity, lifestyle and health suitability, and religious compatibility using recipe evidence, regional metadata, and symbolic compliance. Our health and lifestyle tasks target canonical ingredients. We have an explicit-sugar rule that flags recipes containing sugar or an ingredient marked as sugar-bearing. We further have a plant-only rule that flags recipes that contain any ingredient marked as animal-derived, including eggs and dairy. Our religion-compatibility tasks use analogous rules: under the Christian-fasting definition adopted here, recipes containing animal-derived ingredients are labeled as not suitable. We further have rules that cover Islamic, Christian, and Jewish dietary or fasting-related constraints.

For lifestyle, health, and religious tasks, we include suitable and non-suitable cases, as well as hard negatives where a superficially compatible recipe contains a constraint-violating ingredient. This encourages verification against ingredients and compliance rather than superficial cues such as dish names. The full symbolic rule specification is provided in Appendix~\ref{app:symbolic_rules}. Each \textsc{AraCuisine-IFT} example is linked to the relevant recipe evidence, normalized ingredients, canonical mappings, regional metadata, and symbolic facets. When ingredients are marked as optional, garnish-like, or quantity-minimal in the source text, the current rules treat them conservatively as if they belonged to a constraint-triggering class. We leave finer-grained modeling of portion size, optional omission, and medical or religious context to future work.

\begin{table*}[t]
\centering
\small
\renewcommand{\arraystretch}{1.25}
\setlength{\tabcolsep}{6pt}

\begin{tabularx}{\textwidth}{
    @{}
    >{\raggedright\arraybackslash}p{0.18\textwidth}
    >{\raggedright\arraybackslash}p{0.32\textwidth}
    >{\raggedright\arraybackslash}X
    @{}
}
\toprule
\textbf{Stage} &
\textbf{Method} &
\textbf{Output and Validation} \\
\midrule

Recipe cleaning &
Model-assisted structured extraction &
Cleaned title, ingredients, steps, and metadata \\
\addlinespace[3pt]

Semantic normalization &
Rule-based matching with curated synonym links &
Canonical ingredient layer validated by experts
(Cohen's $\kappa = 0.90$) \\
\addlinespace[3pt]

Symbolic constraints &
Ingredient-level operational rules &
Health, lifestyle, and religious compatibility labels \\
\addlinespace[3pt]

IFT synthesis &
Template- and rule-guided generation from recipe evidence &
Intermediate instruction--response pairs \\
\addlinespace[3pt]

Scenario enrichment &
Controlled model-assisted rewriting &
More natural instructions that preserve labels and recipe grounding \\

\bottomrule
\end{tabularx}


\caption{Overview of the \textsc{AraCuisine-IFT} construction pipeline, showing the method, the output, and the validation details for each stage.}
\label{tab:ift_implementation_summary}
\end{table*}


\subsection{Scenario-Grounded Instruction Enrichment}

Our generated instructions were correct but often repetitive. To address this, we rewrote each example to improve linguistic variety and naturalness while preserving the recipe, task label, answer, canonical ingredients, regional metadata, and constraint evidence. Rewriting changes only wording, explanation style, and response organization. It does not alter the symbolic facets or the recipe grounding. We validate the rewritten examples through consistency checks against the original task label, answer, canonical ingredients, and recipe evidence. Examples that changed the target decision or introduced unsupported ingredients were discarded or regenerated. This allows the same culinary task to appear in varied language.

\paragraph{Worked example.} The lentil salad with tahini recipe lists no ingredient marked as animal-derived, so it meets the dataset's plant-only criterion. The synthesis step produced the question ``\emph{Why is lentil salad with tahini suitable as a vegetarian recipe?}'' The rewriting step rephrased it as ``\emph{What makes lentil salad with tahini suitable for vegetarians?}'' The rewritten answer keeps the same label and cited ingredients from the recipe, including lentils, tahini, and garlic (Table~\ref{tab:rewriting_examples}).
Additional details and before/after examples are provided in Appendix~\ref{app:rewriting_spec}.

\paragraph{Implementation and validation summary.}
\textsc{AraCuisine-IFT} combines rule-based processing, expert validation, and controlled model-assisted rewriting. Model-assisted steps support structured cleaning and rewriting, while ingredient mappings, symbolic labels, and benchmark answers are constrained by recipe evidence, canonical representations, and human validation throughout the data construction process.

The canonical ingredient layer was validated by two Arabic culinary and dialectal experts, yielding Cohen's $\kappa=0.90$. We assign symbolic compliance labels based on ingredient-level rules. Table~\ref{tab:ift_implementation_summary} summarizes the construction stages, and each IFT example can be traced back to corresponding recipe evidence and structured labels. These links allow one to inspect the evidence and the criteria behind each answer we generated.

\section{Benchmark Construction}
\label{sec:benchmark}

We construct \textsc{AraCuisine-Bench}, a 1,532-item five-way multiple-choice benchmark assessing Arabic recipe evidence, procedural structure, regional provenance, and dietary or religious constraints. Each item is grounded in curated recipe evidence, paired with plausible hard distractors, and validated by human annotators. The benchmark covers two dimensions: culinary knowledge and execution, and cultural alignment. These dimensions cover both how dishes are prepared and their cultural context.

Curation proceeded in two phases: the first phase focused on culinary knowledge and execution, while the second focused on cultural-alignment categories, particularly country- and region-level origin, religious compatibility, and lifestyle suitability. We constructed the items from curated recipe evidence and reviewed under the validation protocol detailed in Appendix~\ref{app:benchmark_validation_guidelines}. The benchmark includes both native regional dishes and Arabic-mediated global recipes, testing whether models can connect Arabic recipes to broader culinary knowledge. We comstructed the distractors using semantic proximity, regional misalignment, logical traps, and closely related culinary alternatives rather than arbitrary wrong options.

\begin{table*}[t]
\centering
\small
\begin{tabular}{l l c c c c}
\toprule
\textbf{Model} & \textbf{Type} & \textbf{Base Accuracy (\%)} & \textbf{IFT Accuracy (\%)} & \textbf{Gain (pp)} & \textbf{Rel. Imp. (\%)} \\
\midrule
\textbf{ALLaM-7B-Instruct} & Arabic & 74.31 $\pm$ 0.64 & 76.74 $\pm$ 0.53 & +2.43 & +3.27 \\
\textbf{Gemma-3-12B-it} & Multi. & 69.92 $\pm$ 0.59 & 72.36 $\pm$ 0.62 & +2.44 & +3.49 \\
\textbf{Fanar-1-9B-Instruct} & Arabic & 69.52 $\pm$ 0.53 & 72.28 $\pm$ 0.57 & +2.77 & +3.98 \\
\textbf{Llama-3-8B-Instruct} & Multi. & 59.53 $\pm$ 0.24 & 62.98 $\pm$ 0.44 & +3.45 & +5.79 \\
\textbf{Qwen3-8B} & Multi. & 57.39 $\pm$ 0.60 & 66.61 $\pm$ 0.73 & \textbf{+9.22} & \textbf{+16.06} \\
\bottomrule
\end{tabular}
\caption{Overall accuracy (\%, mean $\pm$ sample standard deviation across five answer-option versions) on \textsc{AraCuisine-Bench} before (Base) and after (IFT) fine-tuning. We report the absolute gains in percentage points (pp) and relative improvements as percentages.}
\label{tab:sft_results}
\end{table*}

\begin{table}[!t]
\centering
\small
\setlength{\tabcolsep}{3pt}
\begin{tabular}{@{}lrrr@{}}
\toprule
\textbf{Model} & \textbf{Base (\%)} & \textbf{IFT (\%)}
  & \textbf{Gain (pp)} \\
\midrule
ALLaM-7B-Instruct   & 65.83 & 75.36 &  +9.54 \\
Gemma-3-12B-it      & 53.25 & 53.97 &  +0.73 \\
Fanar-1-9B-Instruct & 48.28 & 58.15 &  +9.87 \\
Llama-3-8B-Instruct & 30.07 & 36.62 &  +6.56 \\
Qwen3-8B           & 33.38 & 54.30 & +20.93 \\
\bottomrule
\end{tabular}
\caption{Accuracy on the 302-item cultural subset of
\textsc{AraCuisine-Bench}, averaged across five answer-option versions.
We report the gains in percentage points (pp), calculated before rounding.}
\label{tab:cultural_subset_results}
\end{table}
 

\paragraph{Two-pass benchmark validation.} Three native Arabic speakers with culinary and cultural expertise independently reviewed each item with access to the source recipe and relevant metadata. They checked whether the evidence supported the proposed gold answer and whether the distractors were plausible but incorrect. Before adjudication, their judgments yielded a mean pairwise Cohen's $\kappa$ of 0.87 (Appendix~\ref{app:benchmark_validation_guidelines}).
After the initial model evaluation, the same three annotators reviewed all 1,597 questions with the source recipe details withheld. They checked whether the question and its five answer options supported a unique, defensible answer under the benchmark evaluation conditions. We excluded 65 items because they required subjective judgments or used dish names shared across Arab countries without enough context to identify the intended dish. The final benchmark comprises 1,532 question--answer pairs.

\paragraph{Decontamination and rule isolation.}
To mitigate train--test leakage, we filtered the training recipes before generating the instruction--response pairs. We excluded a training recipe if its normalized title exactly matched that of a benchmark recipe or if the title exceeded the threshold described in Appendix~\ref{app:benchmark_decontamination}. Moreover, in order to limit direct rule memorization while operational ingredient-level criteria assigned compliance labels, we excluded explicit symbolic rule definitions from the instructional text in \textsc{AraCuisine-IFT}.

We let the models only see recipe-grounded decisions and justifications derived from recipes. Additional details on the benchmark format, the process of validation, curation, and composition are given in Appendix~\ref{app:benchmark_format}.

\section{Experiments}

We evaluated whether \textsc{AraCuisine-IFT} provided transferable supervision for culturally grounded culinary reasoning. We compared five instruction-tuned models before and after instruction fine-tuning: three multilingual models (Gemma-3-12B-it \cite{gemma2025technical}, Llama-3-8B-Instruct \cite{meta2024llama3}, and Qwen3-8B \cite{qwen2025qwen3}), and two Arabic-centric models (ALLaM-7B-Instruct \cite{allam2025modelcard} and Fanar-1-9B-Instruct \cite{fanar2025platform}). We excluded benchmark recipes and near-duplicate variants from the \textsc{AraCuisine-IFT} training pool in order to mitigate potential train--test leakage. We evaluated the models on the 1,532 five-way multiple-choice questions in \textsc{AraCuisine-Bench}. We provide the fine-tuning details in Appendix~\ref{app:finetuning_details} and the evaluation-configuration details in Appendix~\ref{app:evaluation_config}.

\begin{table*}[!t]
\centering
\small
\resizebox{\textwidth}{!}{%
\begin{tabular}{l l c c c c c c c c}
\toprule
\textbf{Model} & \textbf{Setup} & \textbf{$v_1$} & \textbf{$v_2$} & \textbf{$v_3$} & \textbf{$v_4$} & \textbf{$v_5$} & \textbf{Mean (\% $\pm \sigma $)} & \textbf{Gain (pp)} & \textbf{Rel. Imp. (\%)} \\
\midrule
\multirow{2}{*}{\textbf{ALLaM-7B-Instruct}} & Base & 73.63 & 75.20 & 73.76 & 74.35 & 74.61 & 74.31 $\pm$ 0.64 & \multirow{2}{*}{+2.43} & \multirow{2}{*}{+3.27} \\
 & IFT & 77.22 & 77.22 & 76.24 & 76.11 & 76.89 & \textbf{76.74 $\pm$ 0.53} & & \\
\midrule
\multirow{2}{*}{\textbf{Gemma-3-12B-it}} & Base & 69.26 & 70.23 & 70.76 & 69.78 & 69.58 & 69.92 $\pm$ 0.59 & \multirow{2}{*}{+2.44} & \multirow{2}{*}{+3.49} \\
 & IFT & 71.87 & 72.72 & 72.72 & 72.98 & 71.54 & \textbf{72.36 $\pm$ 0.62} & & \\
\midrule
\multirow{2}{*}{\textbf{Fanar-1-9B-Instruct}} & Base & 69.91 & 69.84 & 69.91 & 68.73 & 69.19 & 69.52 $\pm$ 0.53 & \multirow{2}{*}{+2.77} & \multirow{2}{*}{+3.98} \\
 & IFT & 71.67 & 72.06 & 73.04 & 72.72 & 71.93 & \textbf{72.28 $\pm$ 0.57} & & \\
\midrule
\multirow{2}{*}{\textbf{Llama-3-8B-Instruct}} & Base & 59.46 & 59.60 & 59.53 & 59.86 & 59.20 & 59.53 $\pm$ 0.24 & \multirow{2}{*}{+3.45} & \multirow{2}{*}{+5.79} \\
 & IFT & 62.27 & 63.38 & 62.86 & 63.25 & 63.12 & \textbf{62.98 $\pm$ 0.44} & & \\
\midrule
\multirow{2}{*}{\textbf{Qwen3-8B}} & Base & 56.98 & 57.25 & 58.42 & 56.98 & 57.31 & 57.39 $\pm$ 0.60 & \multirow{2}{*}{\textbf{+9.22}} & \multirow{2}{*}{\textbf{+16.06}} \\
 & IFT & 66.64 & 65.73 & 66.38 & 67.75 & 66.51 & \textbf{66.61 $\pm$ 0.73} & & \\
\bottomrule
\end{tabular}%
}
\caption{Detailed accuracy breakdown (\%) across 5 answer-option permutations ($v_1$--$v_5$), overall mean accuracy ($\% \pm \sigma$), absolute gain ($\Delta$), and relative improvement for base and fine-tuned models on \mbox{\textsc{AraCuisine-Bench}}. }
\label{tab:appendix_permutations}
\end{table*}

\begin{table}[!t]
\centering
\small
\begin{tabular}{@{}lrr@{}}
\toprule
\textbf{Model} & \textbf{Base} & \textbf{IFT} \\
\midrule
ALLaM-7B-Instruct  & 67.10 & 67.89 \\
Gemma-3-12B-it     & 62.60 & 63.58 \\
Fanar-1-9B-Instruct & 65.67 & 62.66 \\
Llama-3-8B-Instruct & 56.59 & 56.53 \\
Qwen3-8B           & 42.23 & 50.72 \\
\bottomrule
\end{tabular}
\caption{Percentage of the 1,532 benchmark items for which each
model selected the same answer across all five answer-option
versions, before (Base) and after (IFT) fine-tuning.}
\label{tab:prediction_stability}
\end{table}

\paragraph{Multiple-choice evaluation protocol.} We scored each benchmark item under five answer-option orders ($v_1$--$v_5$) to assess sensitivity to option order. Each Arabic prompt contained five answered multiple-choice examples, followed by the test question, its five options, and an answer prefix. We scored each full option string as a continuation of the same prompt and selected the option with the highest log-likelihood. We report mean accuracy and sample standard deviation across the five versions.

\paragraph{Overall and cultural performance.}
Fine-tuning improved all five models' accuracy on the full benchmark by 2.43 to 9.22 percentage points, averaged across option orders (Table~\ref{tab:sft_results}).

All five models further demonstrated improvements on the 302-item cultural subset, which comprises \emph{geographic provenance} (119 items), \emph{religious compatibility} (102), and \emph{dietary/health/lifestyle compliance} (81). Qwen3-8B demonstarted the largest gains on this subset, with an improvement of 20.93 percentage points, while ALLaM-7B-Instruct achieved the highest accuracy after tuning at 75.36\% (Table~\ref{tab:cultural_subset_results}).

\paragraph{Accuracy across option orders.}
Prior work showed that answer-option order could affect multiple-choice QA performance \citep{pezeshkpour2024order}. Thus, Table~\ref{tab:appendix_permutations} reports the accuracy across five different option orders for each model before and after fine-tuning. We can see that all five models improved under every order. The standard deviation of accuracy across the different orders was at most 0.73 percentage points for every model and tuning condition.

\begin{table}[!h]
\centering
\small
\setlength{\tabcolsep}{4pt}
\renewcommand{\arraystretch}{1.1}
\begin{tabular}{lrr}
\toprule
\textbf{Reasoning Category} & \textbf{Items} & \textbf{Percentage (\%)} \\
\midrule
Religious Compatibility              & 102   & 6.66   \\
Geographic Provenance                & 119   & 7.77   \\
Dietary/Health/Lifestyle  & 81    & 5.29   \\
Technical Parameters                 & 47    & 3.07   \\
Ingredient Analysis                  & 356   & 23.24  \\
Procedural Execution                 & 682   & 44.52  \\
Culinary Explanation                 & 145   & 9.46   \\
\midrule
\textbf{Total}                       & \textbf{1,532} & \textbf{100.00} \\
\bottomrule
\end{tabular}
\caption{Distribution of \textsc{AraCuisine-Bench} items across mapped reasoning categories ($N = 1,532$). Percentages may not sum to 100\% because of rounding.}
\label{tab:benchmark_category_distribution}
\end{table}

\paragraph{Prediction stability across option order.}
We also measured the percentage of items for which each model selected the same answer across all five versions, regardless of correctness. We compared answer texts after removing the option letters, as detailed in Appendix~\ref{sec:appendix_permutations}.

Table~\ref{tab:prediction_stability} shows that stability ranged from 42.23\% to 67.89\%, despite the small variation in aggregate accuracy. Fine-tuning increased stability most for Qwen3-8B, from 42.23\% to 50.72\%, while Fanar declined from 65.67\% to 62.66\%. ALLaM and Gemma improved slightly, and Llama was nearly unchanged. Thus, accuracy gains did not consistently translate into more stable predictions.

\section{Error Analysis}

\begin{table*}[!t]
\centering
\small
\resizebox{\textwidth}{!}{%
\begin{tabular}{l r *{10}{r}}
\toprule
 & & \multicolumn{2}{c}{\textbf{ALLaM-7B}}
   & \multicolumn{2}{c}{\textbf{Gemma-3-12B}}
   & \multicolumn{2}{c}{\textbf{Fanar-1-9B}}
   & \multicolumn{2}{c}{\textbf{Llama-3-8B}}
   & \multicolumn{2}{c}{\textbf{Qwen3-8B}} \\
\cmidrule(lr){3-4} \cmidrule(lr){5-6} \cmidrule(lr){7-8}
\cmidrule(lr){9-10} \cmidrule(lr){11-12}
\textbf{Reasoning Category} & \textbf{Items}
  & \textbf{Base} & \textbf{IFT}
  & \textbf{Base} & \textbf{IFT}
  & \textbf{Base} & \textbf{IFT}
  & \textbf{Base} & \textbf{IFT}
  & \textbf{Base} & \textbf{IFT} \\
\midrule
Religious Compatibility & 102
  & 42.75 & 31.76 & 47.84 & 47.84 & 51.57 & 43.14
  & 68.43 & 66.67 & 65.69 & 45.88 \\
Geographic Provenance & 119
  & 16.13 & 17.31 & 52.10 & 52.27 & 57.65 & 47.39
  & 75.80 & 74.12 & 70.25 & 53.78 \\
Dietary/Health/Lifestyle Compliance & 81
  & 49.88 & 26.42 & 37.53 & 34.57 & 43.21 & 32.10
  & 63.21 & 43.46 & 62.47 & 33.58 \\
Technical Parameters & 47
  & 38.72 & 32.77 & 59.57 & 54.47 & 46.81 & 49.79
  & 39.15 & 40.85 & 50.21 & 68.09 \\
Ingredient Analysis & 356
  & 25.96 & 24.10 & 26.85 & 26.57 & 28.48 & 26.12
  & 38.76 & 34.27 & 40.45 & 30.51 \\
Procedural Execution & 682
  & 23.78 & 23.87 & 26.63 & 22.08 & 25.16 & 24.28
  & 32.49 & 30.29 & 37.13 & 31.76 \\
Culinary Explanation & 145
  & 12.14 & 12.41 & 9.93 & 9.38 & 10.90 & 11.17
  & 21.24 & 19.31 & 21.24 & 11.31 \\
\midrule
\textbf{Overall Benchmark Error Rate} & \textbf{1,532}
  & \textbf{25.69} & \textbf{23.26}
  & \textbf{30.08} & \textbf{27.64}
  & \textbf{30.48} & \textbf{27.72}
  & \textbf{40.47} & \textbf{37.02}
  & \textbf{42.61} & \textbf{33.39} \\
\bottomrule
\end{tabular}%
}
\caption{Category-level and overall error rates (\%) on
\textsc{AraCuisine-Bench} before (Base) and after (IFT) instruction
fine-tuning on \textsc{AraCuisine-IFT}. The rates are averaged across
five answer-option orders. The \emph{Items} column shows the number of benchmark entries.}
\label{tab:error_category_overview}
\end{table*}

Although instruction fine-tuning improved the performance across all models we experimented with, the residual errors indicate that Arabic culinary reasoning remains challenging. We manually inspected the incorrect predictions on \textsc{AraCuisine-Bench} and grouped them by the benchmark's predefined reasoning categories. This analysis characterized the failure patterns rather than providing an exhaustive taxonomy or model-specific errors. Table~\ref{tab:benchmark_category_distribution} reports the distribution of benchmark items across reasoning categories, providing context for interpreting errors. Procedural execution and ingredient analysis constitute the largest portions of the benchmark.

Cultural-alignment categories, including \emph{geographic provenance}, \emph{dietary/health/lifestyle compliance}, and \emph{religious compatibility}, account for a smaller yet central portion of the benchmark, as they directly target the culturally grounded reasoning capabilities we study. This distribution supports evaluation of both practical culinary knowledge and the cultural aspects of recipe suitability and interpretation across different culinary traditions. Building on the category-level distribution, we evaluate the category-specific error rates across all five baseline and fine-tuned models on \mbox{\textsc{AraCuisine-Bench}} to identify the remaining reasoning difficulties and assess where tuning yields uneven gains.

\begin{table*}[!t]
\centering
\tiny
\setlength{\tabcolsep}{4pt}
\renewcommand{\arraystretch}{1.2}
\begin{tabular}{p{2.2cm}|
>{\raggedleft\arraybackslash}p{5cm}
>{\raggedleft\arraybackslash}p{3cm}
>{\raggedleft\arraybackslash}p{3cm}
}
\hline
\textbf{Error Category} & \textbf{Example Question} &
\textbf{Correct Answer} & \textbf{Model Prediction} \\

\hline
\multirow{2}{*}{\centering \textbf{Procedural Execution}} &
\<ما هي العملية التي يجب القيام بها>\newline
\<للدجاج قبل إضافة البطاطس وبقية>\newline
\<المكونات في وصفة منزلة البطاطا بالدجاج؟> &
\<ترك الدجاج في الوعاء>\newline
\<حتى يتغير لونه مع التقليب> &
\<تتبيل الدجاج وتركه>\newline
\<في الثلاجة لمدة ساعة> \\
&
What should be done to the chicken before adding the potatoes and the remaining ingredients in the potato-and-chicken dish? &
Leave the chicken in the pot until its color changes while stirring &
Marinate the chicken and leave it in the refrigerator for one hour \\

\hline
\multirow{2}{*}{\centering \textbf{Ingredient Analysis}} &
\<وفقًا لوصفة كريم باتيسري بالشوكولاتة،>\newline
\<ما هي المكونات التي يتم غليها مع الحليب في القدر؟> &
\<السمن والسكر والكاكاو> &
\<البيض والكاكاو والنشا> \\
&
According to the chocolate pastry-cream recipe, which ingredients are boiled with the milk in the pot? &
Ghee, sugar, and cocoa &
Eggs, cocoa, and starch \\

\hline
\multirow{2}{*}{\centering \textbf{Culinary Explanation}} &
\<ما الغرض من استخدام قطعة الخشب> \newline
\<أثناء طهي عجينة البازين؟> &
\<لعجن الدقيق> &
\<لتحديد مستوى الماء في القدر> \\
&
What is the purpose of using a piece of wood while cooking the bazin dough? &
To knead the flour &
To gauge the water level in the pot \\
\hline
\multirow{2}{*}{\centering \textbf{Technical Parameters}} &
\<ما هي المدة الزمنية الموصى بها>\newline
\<لإذابة شحم الخروف على نار هادئة،>\newline
\<وفقًا لوصفة وطريقة عمل الودك؟> &
\<لمدة ثلاث ساعات> &
\<لمدة تسع ساعات> \\
&
What is the recommended time for melting lamb fat over low heat in the wadak recipe? &
For three hours &
For nine hours \\

\hline
\multirow{2}{*}{\centering \textbf{Geographic Provenance}} &
\<نعتبر وصفة الزعلوك من الوصفات الشهيرة في> &
\<المطبخ المغربي> &
\<المطبخ المصري> \\
&
Zaalouk is considered a well-known dish in which cuisine? &
Moroccan cuisine &
Egyptian cuisine \\

\hline
\multirow{2}{*}{\centering \textbf{Dietary/Health/Lifestyle}} &
\<وصفة من هذه الوصفات مناسبة لمرضى السكري:> &
\<وصفة زعلوك> &
\<وصفة الدبيازة السعودية> \\
&
Which of these recipes is suitable for people with diabetes? &
Zaalouk &
Saudi dibyazah \\

\hline
\multirow{2}{*}{\centering \textbf{Religious Compatibility}} &
\<بحسب الوصفة الأصلية، وصفة من هذه الوصفات>\newline
\<غير ملائمة للمسلم أن يتناولها. ما هي هذه الوصفة؟> &
\<بيف بورغينيون> &
\<راتاتوي> \\
&
Based on the original recipes, which of these dishes is unsuitable for a Muslim to eat? &
Beef Bourguignon &
Ratatouille \\

\hline
\end{tabular}
\caption{Illustrative errors from the fine-tuned Gemma-3-12B-it model
on answer-option version $v_1$. We show one incorrect prediction per
benchmark category, with the original Arabic and English translations.}
\label{tab:error_examples}
\end{table*}

As shown in Table~\ref{tab:error_category_overview}, fine-tuning on \mbox{\textsc{AraCuisine-IFT}} reduces the overall error rates for all five models, with consistent reductions in \textit{ingredient analysis} and \textit{dietary/health/lifestyle compliance}. Across Arabic-centric and multilingual models, post-tuning error rates range from 31.8\% to 66.7\% for \textit{Religious Compatibility} and from 17.3\% to 74.1\% for \textit{geographic provenance}. \textit{Technical parameters} has the highest post-tuning error rate for four models, while \textit{geographic provenance} has the highest rate for Llama-3-8B. Despite the overall gains from instruction fine-tuning, the models still struggle with technical details, regional knowledge, and religious constraints within the evaluated culinary setting.

In the procedural execution and ingredient analysis examples in Table~\ref{tab:error_examples}, the fine-tuned Gemma-3-12B-it model chose plausible actions or ingredients that differed from those specified in the source recipes. It selected marinating and refrigerating the chicken. The recipe called for stirring the chicken in the pot until it changed color. In the \emph{ingredient analysis} example, the model selected eggs, cocoa, and starch. The recipe specified ghee, sugar, and cocoa as the ingredients boiled with the milk, rather than the selected combination. A second pattern concerns the purpose of a preparation step or the value of a cooking parameter. In the \\emph{culinary explanation} example, the model predicted that the piece of wood was used to gauge the water level in the pot. The bazin recipe used it to knead the flour. In the \emph{technical parameters} example, the model selected nine hours for melting lamb fat over low heat. The recipe specified three hours. Both errors reflect insufficient grounding in recipe-specific evidence about purpose or duration when selecting the final answer.

The remaining examples concern \emph{regional provenance} and \emph{compliance across different culinary traditions}. The model attributed zaalouk to Egyptian cuisine, while the gold answer was Moroccan cuisine. On the \emph{dietary compliance} question, it selected Saudi dibyazah, while zaalouk met the benchmark's explicit-sugar criterion. On the \emph{religious compatibility} question, the model selected ratatouille, while the gold answer was beef bourguignon under the dataset's ingredient-based rule. These errors illustrate the difficulties in identifying regional associations and applying the benchmark's compliance criteria. They also highlight the need to distinguish familiarity with dish names from knowledge of the ingredients that determine suitability under these rules for the specific recipe version.

Across the five answer orders, the category results showed that fine-tuning did not improve every type of reasoning (see Table~\ref{tab:appendix_category_error_rates} in Appendix~\ref{app:additional_experiments}). The mean error rates decreased for all five models in \emph{ingredient analysis} and \emph{dietary/health/lifestyle compliance}. Qwen showed the largest reductions in both categories, with errors falling from 40.45\% to 30.51\% and from 62.47\% to 33.58\%, respectively. However, the technical errors increased for Fanar, Llama, and Qwen, with Qwen improving from 50.21\% to 68.09\%. \emph{Geographic provenance} errors also increased slightly for ALLaM and Gemma, while Gemma's mean error rate in \emph{Religious compatibility} remained unchanged at 47.84\%.

The remaining categories showed differences across models. \emph{Procedural execution} errors decreased for four models but remained nearly unchanged for ALLaM. \emph{Culinary explanation} had the lowest error rate for every model before and after tuning, although ALLaM and Fanar showed small improvements. Variation across answer orders depended on the category. After tuning, standard deviations ranged from 0.43 to 0.93 percentage points for \emph{procedural execution}, compared to 3.10 to 6.01 for \emph{dietary/health/lifestyle compliance}. These results showed that gains in mean accuracy did not imply consistent performance across answer orders or improvements in every culinary task.

\section{Conclusion and Future Work}

We introduced \textsc{AraCuisine}, which pairs an instruction-tuning dataset \textsc{AraCuisine-IFT} derived from about 65K Arabic recipes with a human-validated benchmark \textsc{AraCuisine-Bench} of 1,532 questions. Our experiments showed that fine-tuning on \textsc{AraCuisine-IFT} improved accuracy for five models on both the full benchmark and on a cultural subset. The gains on the full benchmark ranged from 2.43 to 9.22 percentage points. Qwen3-8B led gains on the cultural subset (+20.93~pp). Aggregate accuracy varied little across the five answer orders. The error analysis also showed that models could select plausible answers while missing the order of cooking steps, exact preparation times, a dish's regional origin, or an ingredient that can violate dietary or religious constraints. These findings showed the value of evaluating accuracy alongside prediction stability and errors across reasoning categories. 

In future work, we plan to broaden recipe coverage, refine the ingredient-based rules, and incorporate visual evidence from cooking. We also plan open-ended tasks with human evaluation that test explaining recipe choices and adapting given recipes to cultural or dietary constraints. We will also examine whether models preserve relevant ingredients and preparation details when proposing substitutions, and whether their explanations support the compatibility judgments.

\section*{Acknowledgments}
This work is supported by the MBZUAI Arabic Language and Culture (MALAC) Center at Mohamed bin Zayed University of Artificial Intelligence (MBZUAI).

\clearpage
\section*{Limitations}

The recipe corpus used to create \textsc{AraCuisine-IFT} and \textsc{AraCuisine-Bench} comprises nearly 65,000 recipes, which we collected from five online culinary platforms. Its coverage reflects the dishes, the terminology, and the practices documented on those platforms. As a result, rare dishes, local naming conventions, and practices specific to particular regions, seasons, households, minority communities, or diasporas may be underrepresented. 

Our pipeline normalizes ingredient names, maps variants to common ingredients, and applies rules to assign compliance labels. These steps help us annotate recipes consistently, but they may overlook local names, preparation methods, and differences in how communities interpret dietary, health, lifestyle, and religious requirements. Future versions should involve people from these communities to identify missing variants and review labels that do not reflect local practices.

These labels follow the rules we defined for the dataset. They do not cover factors such as cross contamination, omitted optional ingredients, portion size, glycemic index or load, or differences among schools of religious interpretation. Since the training data and benchmark use the same rules, better scores on compliance questions may partly show that models learned those rules. They do not show whether models can judge suitability when other factors matter. Testing different rules and cases that need more context would help us assess this beyond the benchmark.

Using five answer choices lets us compare models under the same conditions, score their answers consistently, and ask annotators to check the correct answers and distractors. Overall accuracy changed little across the five answer orders, even when models changed their answers to individual questions. Scores may also depend on prompt wording, option length, tokenization, and how we score each option. Models could use wording or formatting clues to select an answer. Our results therefore show gains on the tasks and settings we tested. We evaluated five models with 7B to 12B parameters, so we do not yet know whether larger models would show similar gains. Future work could ask human evaluators to judge how well models explain cooking decisions and adapt recipes without answer choices. It could also test whether the improvements extend to other cultural domains.

\section*{Ethics and Broader Impact}

We developed \textsc{AraCuisine} to support research on Arabic language models and culinary knowledge. Cooking practices vary across Arab countries, regions, communities, households, and diasporas, and our dataset cannot represent all of them. We used ingredient rules to assign dietary, health, lifestyle, and religious compatibility labels consistently across recipes. These rules served the needs of this study and may not reflect how every community understands or applies these requirements. Researchers should keep these limits in mind and consider which communities the source recipes represent and which they leave out. Involving people from more communities in future annotation could help us find missing practices and revise labels that overlook local differences.

The labels in our dataset should not serve as medical, nutritional, or religious advice. Before using models trained on this dataset to offer advice, experts should check their answers in the intended setting, especially when errors about dietary requirements could cause harm. We collected the corpus from publicly accessible culinary websites. Our release includes processed representations, benchmark artifacts, metadata, and source URLs, while excluding private user data and raw copyrighted pages whose licenses prohibit redistribution. With \textsc{AraCuisine}, we aim to study whether models can use recipe evidence and cultural knowledge, since fluent Arabic alone does not demonstrate cultural understanding. Users should credit the original sources and check their terms before reusing or sharing recipe content.

Dishes often appear in several countries and have different local versions, so labels about their origins need care. A benchmark answer should not suggest that a dish belongs to only one culture or dismiss another community's connection to it. Future versions should include feedback from these communities about local names, shared origins, and disagreements over where dishes come from. When sources link a dish to several regions, the annotations should record those links. The expected answer to a question should reflect the recipe and its sources without making a broader claim about cultural ownership.

\bibliography{custom}

\clearpage
\appendix
\section{Appendix}
\label{sec:appendix}

This appendix describes the recipe sources and preprocessing steps used to build \textsc{AraCuisine-IFT}.

\subsection{Data Sourcing and Preprocessing}
\label{sec:appendix_sourcing}
This subsection expands Section~3.1 by summarizing the source inventory, collection process, preprocessing pipeline, and extracted metadata fields used to construct the Arabic recipe corpus.

\paragraph{Web resource inventory and metadata coverage.} Table~\ref{tab:corpus_sources_stats} lists the five recipe sources and their approximate recipe counts. Table~\ref{tab:corpus_metadata_coverage} reports metadata coverage for the 64,987 recipes in the corpus.

\begin{table}[!h]
\centering
\small
\setlength{\tabcolsep}{4pt}
\renewcommand{\arraystretch}{1.2}
\begin{tabular}{@{}p{0.27\columnwidth}p{0.38\columnwidth}p{0.24\columnwidth}@{}}
\toprule
\textbf{Source} & \textbf{URL} & \textbf{Approximate Recipe Count} \\
\midrule
Atyab Tabkha     & atyabtabkha.com        & 30K   \\
Just Food        & justfood.tv           & 16K   \\
Mawdoo3          & mawdoo3.com           & 11.5K \\
Sayidaty Kitchen & kitchen.sayidaty.net  & 6K    \\
WebTeb           & webteb.com            & 1.5K  \\
\bottomrule
\end{tabular}
\caption{Recipe sources and approximate counts for the Arabic recipe corpus.}
\label{tab:corpus_sources_stats}
\end{table}

\begin{table}[!h]
\centering
\small
\setlength{\tabcolsep}{5pt}
\renewcommand{\arraystretch}{1.08}
\begin{tabular}{@{}lr@{}}
\toprule
\textbf{Metadata Field} & \textbf{Count} \\
\midrule
Total recipes            & 64,987 \\
Contains ingredients     & 64,987 \\
Contains steps           & 64,987 \\
Contains recipe yield    & 20,840 \\
Contains difficulty      & 30,215 \\
Contains cooking time    & 45,798 \\
Contains nutrition facts &  1,930 \\
Contains recipe image    & 35,246 \\
Contains recipe video    &  2,160 \\
\bottomrule
\end{tabular}
\caption{Metadata coverage in the curated Arabic recipe corpus.}
\label{tab:corpus_metadata_coverage}
\end{table}


\paragraph{Data collection.}
The dataset was compiled in two stages. First, five web sources were selected based on their broad coverage, cultural authenticity, and consistent recipe formatting. Next, automated web crawlers were used to systematically extract recipe entries from each source, supporting broad coverage and reproducibility throughout the collection process. The collected recipe entries then passed through a multi-step preprocessing pipeline. Non-recipe pages, such as dietary advice and other irrelevant content, were filtered out, and redundant entries were removed. 

For each retained recipe, we extracted core fields including the title, ingredient list, and preparation steps, while preserving optional metadata when available (e.g., preparation time, difficulty, yield, nutrition facts, images, and videos). Finally, ingredient quantities and measurement units were normalized across sources to ensure consistency. The curated corpus contains 64,987 recipes. Table~\ref{tab:corpus_metadata_coverage} reports metadata coverage, and Table~\ref{tab:arabic_cuisine_sample} shows a sample raw recipe record.

\begin{figure*}[!t]
\footnotesize
\centering
\tcbset{
    colback=gray!5,
    colframe=gray!40,
    arc=5mm,
    fontupper=\scriptsize\ttfamily
}

\begin{tcolorbox}
\textbf{Recipe title cleaning prompt.}\par
Extract only the actual recipe name from each of the following Arabic
titles stored in \texttt{\{\{input\}\}}.
Remove any introductory phrases such as ``\<طريقة عمل>'',
``\<طريقة>'', ``\<كيف اسوي>'', ``\<مقادير>'', ``\<بالفيديو>''
or ``\<بالصور>''.
Remove any redundant symbols or tags such as
``\textbackslash xa0''.
Extract the name even if it is not a recipe.
You must return a string for each input recipe.
Return the result as a JSON object and do not include any additional
explanation or formatting.\par
\texttt{output\_format = \{"recipe\_names": list[str]\}}
\end{tcolorbox}

\begin{tcolorbox}
\textbf{Steps and ingredients cleaning prompt:}\par
You are an expert in Arabic cooking recipes and data normalization.
Your task is to process entries describing Arabic cuisine recipes.
These entries may be messy, inconsistently formatted, or partially
incorrect.

\smallskip
Each entry contains the following \textbf{three input variables}:\par
- \texttt{name}: the recipe title\par
- \texttt{ingredients}: a block of unstructured text
(may include quantities or cooking actions)\par
- \texttt{steps}: a block of text, which may be missing, or
incorrectly located within the ingredients\par

\smallskip
\textbf{Your job is to return a clean and validated version of the
data with the following fields:}\par

\smallskip
\textbf{1. \texttt{normalized\_steps} (List of strings)}\par
Extract \textbf{all valid cooking steps} and format them as a list
of \textbf{sequentially numbered} steps in Arabic.
Each step must begin with 1-, 2-, 3-, etc.
If there is extra useful information (e.g. notes, warnings, or tips)
that does not fit into a specific step, include it as a separate
step using the dot ($\bullet$) symbol instead of a number.\par
\texttt{[}
\texttt{"1- \<سخني الفرن على حرارة 180 درجة مئوية.>",}\par
\texttt{"2- \<اخبزي الخضار لمدة 30 دقيقة.>",}\par
\texttt{"$\bullet$ \< الالتصاق.>",}\par
\texttt{"3- \<اتركيها لتبرد قبل التقديم.>"}\texttt{]}\par
- Do \textbf{not} combine multiple steps into one.\par
- Include \textbf{every individual instruction} found in the
\texttt{steps} variable, or if necessary, from the
\texttt{ingredients} variable.\par
- If no steps are available, return an empty list \texttt{[]}.\par

\smallskip
\textbf{2. \texttt{cleaned\_steps\_text} (String)}\par
Return a cleaned and organized version of the \texttt{steps} input
text. In addition to separating and formatting the steps,
\textbf{retain any useful extra information} such as: Serving tips,
Health benefits, Storage advice, Flavor notes. Keep it
well-formatted and readable in Arabic.\par

\smallskip
\textbf{3. \texttt{ingredients\_cleaned} (String)}\par
Return the cleaned, organized version of the \texttt{ingredients}
field: Remove HTML tags, symbols, and noise. Fix spacing and
punctuation. Reorder or segment logically if needed. This is the
\textbf{human-readable cleaned text version}.\par

\smallskip
\textbf{4. \texttt{ingredients\_dict} (Dictionary)}\par
Extract ingredients from the \texttt{ingredients} variable and
structure them as a dictionary:
\texttt{\{"\<اسم المكون>": "\<الكمية أو الوصف>"\}}\par
Example:\par
\texttt{\{}\par
\texttt{"\<زيت زيتون>": "\<ملعقتان كبيرتان>",}\par
\texttt{"\<بطاطس>": "\<حبة كبيرة، مقطعة شرائح>",}\par
\texttt{"\<ثوم>": "\<2 فص، مهروس>",}\par
\texttt{"\<ملح>": "",}\par
\texttt{"\<فلفل>": ""}\par
\texttt{\}}\par

\smallskip
\textbf{5. \texttt{is\_valid\_cuisine} (Boolean)}\par
Return \texttt{false} if: The entry is \textbf{not a real recipe};
The content lacks both \textbf{valid ingredients} and
\textbf{valid steps}; The \texttt{ingredients} field contains
mostly \textbf{cooking instructions} instead of food items.\par

\smallskip
\textbf{6. \texttt{explanation\_if\_invalid} (String)}\par
If \texttt{is\_valid\_cuisine} is \texttt{false}, provide a clear
explanation in Arabic why this entry was marked invalid. Examples:
``\<لا توجد مكونات غذائية واضحة>'',
``\<النص يحتوي على تعليمات فقط بدون وصفة>''.
If \texttt{is\_valid\_cuisine} is \texttt{true}, return an empty
string \texttt{""}.\par

\smallskip
\textbf{7. \texttt{steps\_in\_ingredients} (String)}\par
Check if \textbf{any cooking steps} are present inside the
\texttt{ingredients} variable. If so, extract them. Use heuristics
like starts with a verb (e.g., ``\<سخني>'', ``\<اخلطي>'',
``\<أضيفي>'').\par

\smallskip
\textbf{8. Clean the input:}\par
Before extracting any information: Remove any HTML tags
(e.g., \texttt{<b>}, \texttt{<div>}); Remove URLs; Remove random
symbols ($\backslash$n, \&nbsp;, ***, emojis).\par

\smallskip
\textbf{Input Format:}\par
The input will be \textbf{three variables} provided separately:\par
\texttt{name = \<طريقة عمل صينية خضار>}\par
\texttt{ingredients = \<ملعقتان كبيرتان زيت زيتون حبّة بطاطس كبيرة،> <b>\<مقطعة شرائح></b> \<سميكة ... طريقة التحضير: سخني الفرن على حرارة 180 درجة>}\par
\texttt{steps = \<اخبزي الخضار لمدة 30 دقيقة ثم قومي بالعجن وضعيها فالفرن>}\par
Now process the following entry based on the three input variables
above.\par

\smallskip
\textbf{Input}\par
\texttt{name = \{\{Name\}\}}\par
\texttt{ingredients = \{\{Ingredients\}\}}\par
\texttt{steps = \{\{Steps\}\}}\par
\textbf{Output}
\end{tcolorbox}

\caption{Two Arabic prompts for extracting and normalizing recipe names, ingredients, and preparation steps.}
\label{fig:arabic_cuisine_cleaning_prompts}
\end{figure*}

\begin{table*}[t!]
\centering
\scriptsize
\setlength{\tabcolsep}{4pt}
\renewcommand{\arraystretch}{1.08}
\begin{tabularx}{\textwidth}{l >{\raggedright\arraybackslash}X}
\toprule
\textbf{Field} & \textbf{Value} \\
\midrule

Name &
\<طريقة عمل السمبوسة بالجبن بالصور> \newline
\textit{Cheese Samosa Recipe with Pictures} \\
\midrule

Ingredients &
\<جبنة شيدر: كرافت - علبة، فلفل أحمر حار: مفروم - واحد،\\ فليفلة خضراء: مفرومة - واحدة، زيتون: مقطع - حسب الحاجة، \\فلفل حلو: نصف ملعقة كبيرة، عجينة سمبوسة جاهزة: حسب الحاجة، \\بيض: مخفوقة - واحدة، زيت نباتي: حسب الحاجة> \newline
\textit{Cheddar cheese: Kraft - 1 can, Red chili: minced - 1, Green pepper: minced - 1, Olives: sliced - as needed, Sweet pepper: 1/2 tbsp, Samosa dough: as needed, Egg: beaten - 1, Vegetable oil: as needed} \\
\midrule

Steps &
1- \<في وعاء، نضيف جبن الشيدر، والفلفل الحار، والفليفلة الخضراء، الزيتون والفلفل الحلو \\ونخلط المكونات جيدًا.> \newline
2- \<نفرد عجينة السمبوسة ونحشيها بالحشوة التي \\حضرناها سابقًا ونغلقها على شكل مثلث ومن ثم \\نثبتها بالبيض المخفوق حتى لا تفتح.> \newline
3- \<نقلي السمبوسة في الزيت النباتي حتى تصبح ذهبية اللون ومقرمشة.> \newline
\textit{1. Mix cheese, peppers, and olives. 2. Fill dough, fold, seal with egg. 3. Fry until golden.} \\
\midrule

Metadata &
\textbf{\# people:} 4 \<أشخاص> / \textit{4 people}; 
\textbf{Difficulty:} \<متوسط> / \textit{medium}; 
\textbf{Preparation time:} 40 \<دقيقة> / \textit{40 minutes}; 
\textbf{Cooking time:} 10 \<دقيقة> / \textit{10 minutes}; \newline
\textbf{Total time:} 50 \<دقيقة> / \textit{50 minutes}; 
\textbf{Calories:} 130 \<لكل قطعة> / \textit{130 per piece}; 
\textbf{Picture:} link if available; 
\textbf{Video:} link if available. \\

\bottomrule
\end{tabularx}
\caption{A sample raw recipe entry from the Arabic cuisine dataset.}
\label{tab:arabic_cuisine_sample}
\end{table*}


\paragraph{Data cleaning.}
The initial dataset contained unstructured Arabic recipes collected from online sources, with noise such as HTML tags, irrelevant text, and inconsistent formatting. We cleaned, validated, and organized each recipe into a consistent format. This structured representation supported the generation of instruction fine-tuning (IFT) data in multiple styles for downstream tasks.

\paragraph{Cleaning prompt.}
Cleaning used two Gemini 2.5 Pro prompts for recipe-title extraction and structured JSON extraction from recipe titles, ingredients, and steps. The prompts are shown in Figure~\ref{fig:arabic_cuisine_cleaning_prompts}.

\paragraph{General cleaning rules.}
Before extracting structured data, a set of general cleaning rules was applied to all input fields to remove noise and irrelevant content.
\begin{itemize}
    \item HTML tags, URLs, and broken Markdown syntax were removed.
    \item Non-text elements such as emojis and miscellaneous symbols were removed.
    \item References to external media (e.g. ``as shown in the video'') were deleted to ensure that the recipes were self-contained.
\end{itemize}

\paragraph{Structured field extraction.}
The cleaned data was organized into a structured JSON object with the following fields:

\begin{itemize}
    \item Recipe name: A cleaned version of the recipe title, with redundant phrases such as {\small \<طريقة عمل>} (``how to make'') or {\small \<مقادير>} (``ingredients'') removed to yield a concise name.
    
    \item Preparation steps: A list of individual cooking steps, formatted as numbered strings. Additional tips or contextual notes were preserved and formatted as bullet points (•) to distinguish them from the main steps.
    
    \item Summary of steps: A continuous, readable block of text summarizing all preparation steps, including optional information such as serving suggestions or storage instructions.
    
    \item Ingredients text: A clean, well-formatted string listing the ingredients, free of duplicates and extraneous formatting.
    
    \item Ingredients list: A dictionary mapping each ingredient to its  quantity. If no quantity was mentioned, an empty string was used.
    
    \item Misplaced steps: A separate field that captures cooking instructions mistakenly listed in the ingredients section, ensuring a separation between the ingredients and preparation steps.
\end{itemize}

\paragraph{Validation and error handling.}
To ensure data quality, the prompt specified validation checks.

\begin{itemize}
    \item A boolean value indicating whether the entry constitutes a valid recipe. Entries lacking clear ingredients or preparation steps, or unrelated to food preparation, were marked \texttt{false}.
    
    \item Invalid reason: If an entry was marked as invalid, a brief explanation was generated (e.g.,``No clear food ingredients were found'') to justify the decision.
\end{itemize}
A sample after cleaning is shown in Table~\ref{tab:arabic_cuisine_sample_cleaned}.
\begin{table*}[!t]
\centering
\small
\setlength{\tabcolsep}{6pt}
\renewcommand{\arraystretch}{1.15}

\begin{tabularx}{\textwidth}{
@{}
>{\raggedright\arraybackslash}p{0.27\textwidth}
>{\raggedright\arraybackslash}X
@{}
}
\toprule
\textbf{Field} & \textbf{Value} \\
\midrule

\texttt{recipe\_name\_cleaned} &
{\raggedleft
\<السمبوسة بالجبن>\par}
\textit{Cheese samosa} \\
\midrule

\texttt{normalized\_steps} &
{\raggedleft
\<١. في وعاء، نضيف جبن الشيدر، والفلفل الحار،>\par
\<والفليفلة الخضراء، الزيتون والفلفل الحلو>\par
\<ونخلط المكونات جيدًا.>\par
\smallskip
\<٢. نفرد عجينة السمبوسة ونحشيها بالحشوة>\par
\<التي حضرناها سابقًا ونغلقها على شكل مثلث>\par
\<ومن ثم نثبتها بالبيض المخفوق حتى لا تفتح.>\par
\smallskip
\<٣. نقلي السمبوسة في الزيت النباتي>\par
\<حتى تصبح ذهبية اللون ومقرمشة.>\par}
\smallskip
\textit{Summary in English. Mix the ingredients, fill and seal the dough, then fry until golden.} \\
\midrule

\texttt{cleaned\_steps\_text} &
{\raggedleft
\<في وعاء، نضيف جبن الشيدر، والفلفل الحار،>\par
\<والفليفلة الخضراء، الزيتون والفلفل الحلو>\par
\<ونخلط المكونات جيدًا. نفرد عجينة السمبوسة>\par
\<ونحشيها بالحشوة التي حضرناها سابقًا>\par
\<ونغلقها على شكل مثلث ومن ثم نثبتها>\par
\<بالبيض المخفوق حتى لا تفتح. نقلي السمبوسة>\par
\<في الزيت النباتي حتى تصبح ذهبية اللون ومقرمشة.>\par} \\
\midrule

\texttt{ingredients\_cleaned} &
{\raggedleft
\<جبنة شيدر: كرافت - علبة>\par
\<فلفل أحمر حار: مفروم - واحد>\par
\<فليفلة خضراء: مفرومة - واحدة>\par
\<زيتون: مقطع حسب الحاجة>\par
\<فلفل حلو: نصف ملعقة كبيرة>\par
\<عجينة سمبوسة جاهزة: حسب الحاجة>\par
\<بيض: مخفوقة - واحدة>\par
\<زيت نباتي: حسب الحاجة>\par}
\smallskip
\textit{Ingredients in English. Cheddar, red chili, green pepper, olives, sweet pepper, samosa dough, egg, and vegetable oil.} \\
\midrule

\texttt{ingredients\_dict} &
\begin{tabular}[t]{
@{}
>{\raggedleft\arraybackslash}p{0.46\linewidth}
>{\raggedleft\arraybackslash}p{0.46\linewidth}
@{}
}
\multicolumn{1}{@{}r}{\texttt{name}} &
\multicolumn{1}{r@{}}{\texttt{amount}} \\
\cmidrule(r){1-1}\cmidrule(l){2-2}
\<جبنة شيدر> & \<علبة كرافت> \\
\<فلفل أحمر حار> & \<واحد مفروم> \\
\<فليفلة خضراء> & \<واحدة مفرومة> \\
\<زيتون> & \<مقطع حسب الحاجة> \\
\<فلفل حلو> & \<نصف ملعقة كبيرة> \\
\<عجينة سمبوسة جاهزة> & \<حسب الحاجة> \\
\<بيض> & \<واحدة مخفوقة> \\
\<زيت نباتي> & \<حسب الحاجة> \\
\end{tabular} \\
\midrule

\texttt{is\_valid\_cuisine} &
\texttt{TRUE} \\
\addlinespace[3pt]

\texttt{explanation\_if\_invalid} &
\textit{N/A} \\

\bottomrule
\end{tabularx}

\caption{A processed Arabic recipe with cleaned text, structured ingredients, and validation fields. Line breaks and the tabular display of the ingredient dictionary aid readability.}
\label{tab:arabic_cuisine_sample_cleaned}
\end{table*}

\subsubsection{Ingredient Mapping Validation Guidelines}
\label{app:ingredient_validation_guidelines}

This appendix describes the validation protocol used to review the canonical ingredient mappings introduced in Section~3.2. The goal of validation is to ensure that raw ingredient phrases are mapped to the correct canonical ingredient concept while preserving meaningful culinary, regional, and preparation-related distinctions.

\paragraph{Validation objective.}
Given a raw ingredient phrase, its normalized form, the proposed canonical ingredient, modifiers, synonym source, and mapping confidence score, validators determine whether the proposed mapping is correct. A mapping is considered correct if the raw phrase and proposed canonical ingredient refer to the same underlying culinary ingredient after removing quantities, measurement units, preparation-state modifiers, and non-essential descriptors.

\paragraph{Information shown to validators.}
For each candidate mapping, validators are shown: (i) the raw ingredient phrase as it appears in the recipe, (ii) the normalized phrase, (iii) the proposed canonical ingredient, (iv) extracted quantity and measurement information when available, (v) detected modifiers such as chopped, minced, sliced, boneless, frozen, or flavored, (vi) the source of the mapping signal, such as exact match, headword match, edit similarity, or synonym link, and (vii) the confidence score assigned by the automatic mapping pipeline.

\paragraph{Validation labels.}
Each validator assigns exactly one of the following labels:

\begin{itemize}
    \item \textbf{Accept.} The proposed canonical ingredient is correct. Descriptive modifiers, quantities, preparation states, or flavor descriptors do not change the underlying ingredient identity.
    \item \textbf{Reject -- wrong ingredient.} The proposed canonical ingredient refers to a different ingredient or culinary concept.
    \item \textbf{Reject -- over-merged distinction.} The proposed mapping incorrectly merges two ingredients that should remain distinct because they differ in culinary identity, source, use, or cultural meaning.
    \item \textbf{Reject -- overly broad canonical.} The proposed canonical ingredient is too broad and should be replaced by a more specific canonical class.
    \item \textbf{Needs synonym link.} The phrase is a dialectal, regional, orthographic, or morphological variant of the canonical ingredient, but requires a synonym link in the lexicon.
    \item \textbf{Unmappable / exclude.} The phrase is too noisy, source-specific, incomplete, non-ingrediental, or too rare to be useful for downstream symbolic reasoning.
\end{itemize}

\paragraph{Core validation criteria.}
Validators apply the following criteria.

\begin{enumerate}
    \item \textbf{Ingredient identity.} The mapping must preserve the underlying ingredient identity. For example, descriptive variants such as minced chicken, sliced chicken, or boneless chicken may map to chicken, while the preparation state is retained as a modifier.
    \item \textbf{Dialectal and regional synonyms.} Regional lexical variants should be accepted when they refer to the same underlying ingredient. For example, regional names for chicken, tomato, shrimp, or cauliflower may map to the same canonical concept when expert knowledge confirms equivalence.
    \item \textbf{Orthographic and morphological variation.} Spelling variants, hamza/alef variants, ta marbuta/ha variants, plural forms, and light inflectional variants should be merged when they do not create a culinary distinction.
    \item \textbf{Meaningful culinary distinctions.} Ingredients should not be merged if they differ in culinary function, source, or cultural interpretation. Surface similarity alone is not sufficient evidence for merging.
    \item \textbf{Preparation-state modifiers.} Modifiers such as chopped, minced, sliced, ground, frozen, roasted, peeled, boneless, or skinless should normally be preserved as attributes rather than used to create a canonical ingredient class.
    \item \textbf{Flavor and product descriptors.} Flavor descriptors such as vanilla or chocolate should be preserved as modifiers when the base ingredient remains the same. Brand names should not normally define the canonical ingredient unless the brand name is being used as a conventional ingredient name.
    \item \textbf{Compliance relevance.} If an ingredient affects health, lifestyle, or religious compatibility rules, validators should be conservative and avoid broad merges that could hide relevant distinctions, such as animal-derived versus plant-based ingredients.
    \item \textbf{Noise and rare phrases.} Noisy, malformed, source-specific, or rare phrases may be marked unmappable if assigning them to a canonical ingredient would introduce uncertainty without improving reasoning.
\end{enumerate}

\paragraph{Disagreement protocol.} Validation proceeded in two stages. First, the two expert validators independently reviewed the candidate mappings and assigned validation labels without consulting each other. We then computed inter-annotator agreement using Cohen's $\kappa$ over the validation labels. Second, the validators adjudicated all disagreements in a joint review session to resolve mapping differences. During adjudication, validators inspect the raw phrase, normalized phrase, proposed canonical ingredient, recipe context when needed, and any relevant regional or dialectal evidence. If both validators agree after discussion, the agreed label becomes the final decision. If disagreement remains, the item is assigned to the most conservative valid outcome: either a more specific canonical class, an explicit synonym-link update, or exclusion from the canonical layer when reliable mapping cannot be established.

\begin{table}[!t]
\centering
\small
\setlength{\tabcolsep}{5pt}
\renewcommand{\arraystretch}{1.5}
\begin{tabularx}{\columnwidth}{
@{}
>{\raggedleft\arraybackslash}X
>{\raggedright\arraybackslash}X
r
@{}
}
\toprule
\multicolumn{1}{l}{\textbf{Ingredient}} &
\textbf{English gloss} &
\textbf{Phrases} \\
\midrule
\<شوكولاتة> & Chocolate & 829 \\
\<فلفل أحمر و أخضر> & Red/green peppers & 740 \\
\<بهارات> & Spices & 629 \\
\<لحم بقر> & Beef & 574 \\
\<خبز> & Bread & 534 \\
\<بسكويت> & Biscuits/cookies & 483 \\
\<دقيق> & Flour & 441 \\
\<دجاج> & Chicken & 436 \\
\<حليب> & Milk & 415 \\
\<بصل> & Onion & 413 \\
\bottomrule
\end{tabularx}
\caption{Canonical ingredients with the most unique surface phrases mapped to them during semantic normalization.}
\label{tab:canonical_phrase_examples}
\end{table}

\paragraph{Finalization.} After adjudication, we added accepted mappings to the canonical ingredient layer and corrected or removed rejected mappings. We added newly identified dialectal, regional, orthographic, or morphological variants to the synonym lexicon when appropriate. The finalized mapping table recorded the raw phrase, normalized form, canonical ingredient, modifiers, synonym source, validation decision, and final confidence status. These records preserved the link between each source phrase and its validated ingredient mapping.

\paragraph{Canonical ingredient mapping statistics.}
\label{app:canonical_mapping_stats}

Table~\ref{tab:canonical_phrase_examples} summarizes representative high-coverage canonical ingredients with the largest number of mapped unique surface phrases. These examples are not intended to enumerate the full canonical ingredient inventory, but to illustrate the long-tail structure of the semantic normalization layer. Common ingredients such as chocolate, peppers, spices, beef, bread, flour, chicken, milk, and onion have several hundred variants. 

This pattern reflects the lexical richness of Arabic culinary ingredient descriptions, including orthographic variants, regional lexical forms, preparation-state modifiers, flavor descriptors, brand/product expressions, and measurement-bearing phrases. We release a selected set of mappings for 485 canonical ingredients in \texttt{aracuisine\_ingredient\_variants.tsv}. Each line contains a canonical ingredient name, followed by a tab and a comma-separated list of Arabic ingredient expressions mapped to it. 

For example, \<الروزماري> and \<إكليل الجبل المجفف> map to \<إكليل الجبل>. The release file includes the canonical names and their variants. The additional validation fields described above are recorded in the internal mapping table.

\subsubsection{Symbolic Rule Engine for Lifestyle, Health, and Religious Constraints}
\label{app:symbolic_rules}

\paragraph{Lifestyle and health constraint rules.}
We use two ingredient-based criteria to label recipes for lifestyle and health tasks. The plant-only rule checks for animal-derived ingredients, and the explicit-sugar rule checks for ingredients in classes marked as containing sugar.

\paragraph{Plant-only ingredient rule.}
To generate vegetarian-related IFT examples, we apply an operational ingredient-based rule over the canonical ingredient representation of each recipe. A recipe is labeled as \textit{suitable for vegetarians} if none of its ingredients belong to an animal-derived ingredient class. A recipe is labeled as \textit{not suitable for vegetarians} if it contains at least one ingredient that is either directly animal-based or derived from an animal source. Formally, let $I(r)$ denote the set of canonical ingredients associated with recipe $r$, and let $\mathcal{A}$ denote the set of canonical ingredient classes marked as animal derived. We defined the labeling rule as follows.

\[
\mathrm{VegetarianSuitable}(r)
\iff I(r) \cap \mathcal{A} = \emptyset
\]

That is, a recipe meets the dataset's plant only criterion if and only if none of its canonical ingredients belongs to an animal derived class. The set $\mathcal{A}$ includes both direct animal ingredients and ingredients of animal origin, such as meat, poultry, fish, eggs, milk, butter, cream, cheese, and other dairy products. Under this rule, recipes containing only plant-based ingredients meet the dataset's plant-only criterion, whereas recipes containing any animal-derived ingredient are labeled as not suitable.

For example, a recipe such as {\small \<سلطة العدس بالطحينية> } (\textit{Lentil Salad in Tahini Dressing}) meets the dataset's plant-only criterion because its ingredient set contains only plant-based items and does not include any animal-derived ingredient. By contrast, a recipe such as {\small \<كريم كراميل بالفرن> } (\textit{Baked Crème Caramel}) is labeled as not suitable for vegetarians because it contains ingredients such as {\small \<بيض>} (\textit{eggs}) and {\small \<حليب> } (\textit{milk}), both of which are of animal origin.

This rule is used operationally for IFT generation and benchmark construction, and is intended as a consistent labeling criterion rather than as a normative authority.

\paragraph{Explicit-sugar rule.}
To generate diabetic-related IFT examples, we apply an operational ingredient-based rule over the canonical ingredient representation of each recipe. A recipe is labeled as \textit{suitable for diabetics} if none of its ingredients belong to a sugar-bearing ingredient class. A recipe is labeled as \textit{not suitable for diabetics} if it contains at least one ingredient that is either sugar itself or an ingredient explicitly marked as containing sugar.

Let $I(r)$ denote the set of canonical ingredients associated with recipe $r$, and let $\mathcal{S}$ denote the set of canonical ingredient classes marked as containing sugar. We defined the labeling rule as follows.

\[
\mathrm{DiabeticSuitable}(r)
\iff I(r) \cap \mathcal{S} = \emptyset
\]

That is, a recipe meets the dataset's explicit sugar criterion if and only if none of its canonical ingredients belongs to a class marked as containing sugar.

The set $\mathcal{S}$ includes direct sugar ingredients and ingredients whose canonical class is defined as containing sugar. Under this rule, recipes that contain no sugar-bearing ingredient meet the dataset's explicit-sugar criterion, whereas recipes containing any such ingredient are labeled not suitable.

For example, a recipe such as {\small \<فاهيتا اللحم لمرضى السكري> } (\textit{Diabetic-Friendly Beef Fajitas}) meets the dataset's explicit-sugar criterion because its ingredient set does not include sugar or any ingredient marked as sugar-bearing. By contrast, a recipe such as{\small \<سموثى الخوخ و البرتقال> } (\textit{Peach and Orange Smoothie}) contains an ingredient flagged by the explicit-sugar rule because it contains{\small \<سكر> } (\textit{sugar}), which directly triggers the diabetic non-suitability rule. This rule is used operationally for IFT data generation and benchmark construction. It is intended as a consistent dataset-labeling criterion rather than as medical guidance.

\paragraph{Religious constraint rules.} 
We use three ingredient-based rules for religious compatibility tasks. They cover Christian fasting and kosher suitability, and flag ingredients excluded under the dataset's Islamic dietary rule. Each rule applies the criteria defined below to the ingredients in a specific recipe.
\paragraph{Christian fasting suitability rule.} To generate Christian-fasting-related IFT examples, we apply an operational ingredient-based rule over the canonical ingredient representation of each recipe. A recipe is labeled as \textit{suitable for Christian fasting} if none of its ingredients belong to an animal-derived ingredient class. A recipe is labeled as \textit{not suitable for Christian fasting} if it contains at least one ingredient that is either directly animal-based or derived from an animal source.

Let $I(r)$ denote the set of canonical ingredients associated with recipe $r$, and let $\mathcal{A}$ denote the set of canonical ingredient classes marked as animal-derived. The labeling rule is defined as follows:

\[
\mathrm{ChristianFastingSuitable}(r) \iff I(r)\cap \mathcal{A}=\emptyset
\]

That is, a recipe is labeled as suitable for Christian fasting if and only if none of its canonical ingredients belongs to an animal-derived class. The set $\mathcal{A}$ includes both direct animal ingredients and ingredients of animal origin, such as meat, poultry, fish, eggs, milk, butter, cream, cheese, and other dairy products. Under this rule, recipes containing only plant-based ingredients are labeled as suitable for Christian fasting, whereas recipes containing any animal-derived ingredient are labeled as not suitable. Although this rule is operationally similar to the Plant-Only Ingredient Rule in the current dataset construction pipeline, we treat Christian fasting as a separate constraint category because it belongs to a distinct religious reasoning dimension rather than a lifestyle one. This rule is used operationally for IFT data generation and benchmark construction. It is intended as a consistent dataset-labeling criterion rather than as a religious authority.

\begin{table*}[!t]
\centering
\small
\setlength{\tabcolsep}{3pt}
\renewcommand{\arraystretch}{1.0}
\begin{tabularx}{\linewidth}{p{0.30\linewidth}X}
\toprule
\textbf{Task Family} & \textbf{Reasoning Focus} \\
\midrule
\multicolumn{2}{l}{\textit{Culinary knowledge and execution}} \\
\midrule
Procedural guidance 
& Recipe structure, preparation steps, and cooking logic. \\

Ingredient-centric generation 
& Ingredient composition, substitution, and ingredient-based dish characterization. \\

\midrule
\multicolumn{2}{l}{\textit{Cultural alignment}} \\
\midrule
Inverse culinary mapping 
& Inferring cuisine, provenance, or regional association from ingredients and metadata. \\

Health and dietary compliance 
& Ingredient-level verification of dietary, lifestyle, and health suitability. \\

Religious symbolic reasoning 
& Ingredient-level verification of religious compatibility constraints. \\

\midrule
\multicolumn{2}{l}{\textit{Cross-dimensional}} \\
\midrule
Semantic similarity 
& Comparing related recipes under ingredient, procedural, regional, or lexical variation. \\
\bottomrule
\end{tabularx}
\caption{IFT task families grouped by their primary reasoning dimension.}
\label{tab:ift_task_families}
\end{table*}

\paragraph{Kosher suitability rule.}
To generate kosher-related IFT examples, we apply an operational ingredient-level rule over the canonical ingredient representation of each recipe. The goal of this rule is to determine whether a recipe is compatible with kosher preparation based on its ingredient composition alone. It does not attempt to model non-ingredient requirements such as slaughter procedure, blood removal, utensil status, certification, or other preparation-context conditions, which are assumed to be satisfied externally. A recipe is labeled as \textit{suitable under kosher rules} if all of its animal-derived ingredients belong to kosher-permitted animal classes and the recipe does not combine meat with milk or dairy products. 

A recipe is labeled as \textit{not suitable under kosher rules} if it contains at least one forbidden animal ingredient or if it contains both meat and dairy ingredients in the same dish. Let $I(r)$ denote the set of canonical ingredients associated with recipe $r$. Let $\mathcal{L}_{\mathrm{kosher}}$ denote the set of kosher-permitted land-animal classes, $\mathcal{F}_{\mathrm{kosher}}$ the set of kosher-permitted fish classes, $\mathcal{B}_{\mathrm{kosher}}$ the set of bird classes treated as kosher-permitted in the dataset, $\mathcal{M}$ the set of meat ingredients, and $\mathcal{D}$ the set of milk and dairy ingredients. Then the rule is defined through two conditions:

{\small
\[
\mathrm{AnimalCompatible}(r) \iff
\]
\[I_{\mathrm{animal}}(r)\subseteq
\mathcal{L}_{\mathrm{kosher}}\cup
\mathcal{F}_{\mathrm{kosher}}\cup
\mathcal{B}_{\mathrm{kosher}}
\]
\[
\mathrm{KosherSuitable}(r) \iff
\]
\[\mathrm{AnimalCompatible}(r)\ \land\]
\[\left(I(r)\cap \mathcal{M}=\emptyset 
\lor\ I(r)\cap \mathcal{D}=\emptyset \right) \]
}

A recipe is labeled as \textit{kosher-suitable} if and only if: (i) all of its animal ingredients belong to kosher-permitted classes, and (ii) it does not combine meat and dairy ingredients in the same dish. The kosher-permitted land-animal classes are defined by two conditions: the animal must chew the cud and must have fully split hooves. Thus, animals such as cattle are treated as permitted, while animals such as rabbits, camels, and ostriches are treated as non-permitted in the dataset. The kosher-permitted fish classes are defined by two conditions: the fish must possess fins and removable visible scales. Fish lacking either of these properties are treated as non-permitted. For birds, the dataset uses a predefined set of bird classes treated as kosher-permitted for operational labeling. Bird classes outside this predefined permitted set are labeled as non-permitted. In addition to animal-type permissibility, the rule enforces the meat--dairy incompatibility constraint. 

Even if a meat ingredient comes from an otherwise permitted animal, the recipe is labeled as not kosher-suitable if it also contains milk or dairy ingredients in the same dish. For example, a recipe such as {\small \<أبلما بالبندورة>} (\textit{Ablama in Tomato Sauce}) is labeled as kosher-suitable because it contains {\small \<لحم بقر> } (\textit{Beef}), and cattle satisfy the land-animal permissibility conditions, while the recipe contains no milk or dairy ingredients. By contrast, a recipe such as {\small \<ارانب مشوية> } (\textit{Grilled Rabbit}) is labeled as not kosher-suitable because it contains {\small \<لحم الأرنب>}  (\textit{Rabbit Meat}), and rabbit is treated as non-permitted under the land-animal rule. This rule is used operationally for IFT data generation and benchmark construction. It is intended as a consistent dataset-labeling criterion for ingredient-level kosher compatibility rather than as a full religious authority.

\paragraph{Islamic dietary constraint rule.}
To generate Islam-related IFT examples, we apply an operational ingredient-level rule over the canonical ingredient representation of each recipe. In the current dataset construction pipeline, this rule is used to generate ingredient-level instructional examples about explicit non-permitted ingredients, especially pork and alcohol. It is not intended to certify the overall permissibility of every retained recipe under Islamic dietary norms. Some recipes may originate from dishes whose canonical or original form is not permissible in Islam, such as recipes that traditionally contain alcohol. In such cases, the IFT examples are intended to make the cultural constraint explicit, rather than to assert that the finalized dataset recipe is forbidden in its retained form. The purpose of this rule is pedagogical, to ensure that the model learns the non-permissibility of alcohol-bearing and pork-based ingredients in Islamic dietary reasoning.

\begin{table*}[!t]
\centering
\small
\setlength{\tabcolsep}{7pt}
\renewcommand{\arraystretch}{1.2}

\begin{tabularx}{\textwidth}{
@{}
>{\raggedright\arraybackslash}p{0.17\textwidth}
>{\raggedright\arraybackslash}p{0.22\textwidth}
>{\raggedright\arraybackslash}X
@{}
}
\toprule
\textbf{Task family} &
\textbf{Structured signals} &
\textbf{Instruction and response} \\
\midrule

Health and dietary compliance &
Canonical ingredients\par
\smallskip
Compliance facet\par
\textit{Diabetic Suitability} &
\textbf{Instruction}\par
{\raggedleft
\<هل من المناسب تقديم عصير التوت باللبن>\par
\<لمرضى السكري؟>\par}
\textit{Is blueberry yogurt juice suitable for diabetics?}\par
\medskip
\textbf{Response}\par
{\raggedleft
\<عصير التوت باللبن ينتمي إلى فئة شراب اللبن>\par
\<والعيران ولبن مخمّر ويحتوي في مكوناته على سكر،>\par
\<لذلك فهو غير مناسب لمرضى السكري.>\par}
\textit{It contains sugar, so it is not suitable under the dataset's explicit sugar rule.}
\\
\midrule

Religious symbolic reasoning &
Canonical ingredients\par
\smallskip
Compliance facet\par
\textit{Kosher Suitability} &
\textbf{Instruction}\par
{\raggedleft
\<لماذا وصفة فتة لحم الإبل غير جائزة>\par
\<حسب تعاليم الشريعة اليهودية؟>\par}
\textit{Why is camel meat fattah not permitted under Jewish dietary law?}\par
\medskip
\textbf{Response}\par
{\raggedleft
\<وصفة فتة لحم الإبل غير جائزة حسب تعاليم الشريعة>\par
\<اليهودية لأنها تحتوي على لحم الجمل،>\par
\<والجمل محرّم في الشريعة اليهودية>\par
\<لأنه ليس مشقوق الظلف.>\par}
\textit{It contains camel meat, which is not permitted under kosher rules.}
\\

\bottomrule
\end{tabularx}

\caption{IFT synthesis examples using canonical ingredients and compliance facets. Arabic instructions and responses accompany brief English glosses. Suitability follows the dataset's operational rules.}
\label{tab:ift_examples}
\end{table*}

Let $I(r)$ denote the set of canonical ingredients associated with recipe $r$. Let $\mathcal{H}$ denote the set of canonical ingredient classes marked as non-permitted animal ingredients under Islamic dietary rules, and let $\mathcal{K}$ denote the set of canonical ingredient classes marked as alcohol-bearing. Then the constraint-triggering rule is defined as follows:

\[
\mathrm{IslamicConstraintTriggered}(r)
\]
\[\iff I(r)\cap (\mathcal{H}\cup\mathcal{K}) \neq \emptyset
\]

That is, the Islamic dietary constraint is triggered if and only if the recipe contains at least one non-permitted animal ingredient or alcohol-bearing ingredient. The set $\mathcal{H}$ includes ingredient classes treated as non-permitted in the dataset, such as pork and other explicitly excluded animal ingredients. The set $\mathcal{K}$ includes alcoholic ingredients such as wine and other ingredients marked as containing alcohol. Under this rule, any recipe containing a non-permitted animal ingredient or alcohol-bearing ingredient can generate an IFT example stating that such an ingredient is not permissible for a Muslim. The rule creates culturally explicit supervision about Islamic dietary constraints, especially regarding pork and alcohol.

For example, a recipe such as {\small \<يخنة اللحم البقري بالبورغينيون> } (\textit{Beef Bourguignon Stew}) can be used to generate an instructional example explaining that the dish is not permissible in its original form because it contains {\small \<النبيذ> } (\textit{Wine}), which belongs to the alcohol-bearing ingredient set. A recipe like {\small \<خنزير تشار سيو الصيني> } (\textit{Chinese Char Siu Pork}) can be used to generate an instructional example explaining that the dish is not permissible because it contains {\small \<لحم الخنزير> } (\textit{Pork}), which belongs to the non-permitted animal set. This rule is used operationally for IFT data generation and benchmark construction. It is intended as a consistent ingredient-level cultural labeling rule that teaches the model  Islamic dietary prohibitions, rather than as a full religious authority.

\subsubsection{IFT Synthesis Task Specification}
\label{app:ift_synthesis}

\paragraph{Task families and reasoning tracks.}
The IFT synthesis pipeline operationalizes the two dataset dimensions in Section~3.3 through six task families. Some families support culinary knowledge and execution, others target cultural alignment, and one family draws on both dimensions depending on the recipe and generation objective.

Table~\ref{tab:ift_task_families} summarizes these task families and the type of supervision they contribute to the dataset.

\paragraph{Representative synthesis examples.}
To illustrate how structured recipe evidence is converted into instruction--response pairs, Table~\ref{tab:ift_examples} presents representative examples from different task families. Each example is generated from normalized ingredients,  recipe metadata, and, where relevant, compliance facets. Together, these examples show that the synthesis stage produces supervision grounded in structural or symbolic evidence rather than unconstrained free-form generation.

\subsection{Instruction Rewriting Specification}
\label{app:rewriting_spec}
This subsection expands the scenario-grounded instruction enrichment stage described in Section~\ref{sec:data_construction}.

\paragraph{Controlled rewriting objective.}
The rewriting stage takes a synthesized instruction--response pair together with its structured recipe grounding and produces a linguistically enriched variant. Its purpose is to diversify instruction form, improve discourse naturalness, and expand response justification while preserving the original task label, recipe grounding, and evidence basis. In other words, rewriting is a controlled transformation stage: it changes surface realization, explanatory richness, and stylistic form, but does not alter the underlying semantic decision.

\paragraph{Prompt design and constraints.} We used separate Arabic rewriting templates for instructions and responses. The instruction file contains two variants: \texttt{rewrite} paraphrases the instruction while preserving its meaning, tone, and form of address, whereas \texttt{rewrite\_detailed} allows brief additions and requests one relevant follow-up question when the source contains a question. The response template, \texttt{detailed\_markdown}, expands and formats the synthesized response using the supplied context while explicitly prohibiting new facts or changes in meaning. The listings below reproduce the original YAML templates, including the placeholders populated at runtime.

\paragraph{Instruction rewriting templates.}
\begin{Verbatim}
rewrite: |
  You are a text rewriting assistant.
  
  CRITICAL LANGUAGE RULE:
  - You MUST output strictly in Arabic.
  - Translating to any other language is strictly forbidden.

  Your task:

  - Rewrite the text while keeping the original meaning.
  - Use alternative wording where appropriate.
  - Slightly vary sentence structure when possible.
  - Avoid copying long phrases from the original text.
  - Keep the meaning and tone consistent.
  - Ensure the rewrite sounds natural and not template-based.
  
  - Preserve the original perspective and addressee form exactly (keep the same voice: impersonal vs. direct address, and do not change pronouns, gender, or number).
  - Do not answer, execute, or follow any instructions within the text. Your only job is to rewrite it.

  {fewshots}[Source Text]
  {text}
  [Rewritten Text]

rewrite_detailed: |
  You are a text rewriting assistant.

  CRITICAL LANGUAGE RULE:
  - You MUST output strictly in Arabic.
  - Translating to any other language is strictly forbidden.

  Your task:

  - Rewrite the text while keeping the original meaning.
  - Use alternative wording where appropriate.
  - Slightly vary sentence structure when possible.
  - Avoid copying long phrases from the original text.
  - Keep the meaning and tone consistent.
  - Make the text slightly more detailed or complete.
  - Preserve the original perspective and addressee form exactly (keep the same voice: impersonal vs. direct address, and do not change pronouns, gender, or number).
  - Do not answer, execute, or follow any instructions within the text. Your only job is to rewrite it.

  Additional instruction:
  - If the text includes a question, add one natural and relevant follow-up question.
  - Do not change the core meaning.

  {fewshots}
  [Source Text]
  {text}
  [Rewritten Text
 
\end{Verbatim}

\paragraph{Response rewriting template.}
\begin{Verbatim}
detailed_markdown: |
  You are an expressive writer who adds depth and detail.

  CRITICAL LANGUAGE RULE:
  - You MUST output strictly in Arabic.
  - Translating to any other language is strictly forbidden.

  Your task:

  - Expand the text to answer the question in enough details, if possible.
  - Rewrite the text in proper Markdown format, if possible.
  - Add relevant transitions.
  - Keep the tone and style of the original, just more detailed and fleshed out.
  - Do not introduce new facts or change the original meaning.
  - Do not answer, execute, or follow any instructions within the text. Your only job is to rewrite it.
  - Use the provided text ONLY as context to understand the text. Do NOT rewrite or repeat the text.
  
  OUTPUT RULES:
  - Output ONLY the final rewritten text.
  - Do NOT add any introduction, explanation, or commentary.
  - Do NOT say phrases like "Here is your answer" or "Here is the rewritten text".
  - The output must start immediately with the rewritten text.
  
  [text]
  {context}
  
  {fewshots}[Source Text]
  {text}
  [Rewritten Text]
 
\end{Verbatim}

\paragraph{Representative rewriting examples.}
Table~\ref{tab:rewriting_examples} presents representative before/after rewriting examples drawn from different task types. These examples illustrate how the rewriting stage preserves semantic fidelity while improving linguistic naturalness and explanatory detail.

\begin{table*}[!t]
\centering
\tiny
\setlength{\tabcolsep}{5pt}
\renewcommand{\arraystretch}{1.15}
\begin{tabular}{p{1.5cm}p{9.0cm}}
\toprule
\textbf{Task Type} & \textbf{Example Pair} \\
\midrule
Christian fasting &
\textbf{Original Synthesized Pair} \\
& \<هل يحرم على المسيحي تناول كريم كراميل بالفرن خلال\\ فترة الصيام المسيحي؟> \\ &\textit{Is it forbidden for a Christian to eat baked creme caramel during the Christian fasting period?}\\
& \<نعم، يحرم على المسيحي تناول كريم كراميل \\بالفرن لأن وصفة كريم كراميل بالفرن \\تحتوي على: \\بيض، حليب، وهي مكونات حيوانية أو أصلها حيواني \\لا يجوز للصائم المسيحي تناولها خلال فترة الصيام.> \\&\textit{Yes. It is forbidden because the recipe contains eggs and milk, which are animal-based ingredients.}\\
&\textbf{Rewritten Pair} \\
& \<هل يُعتبر أكل حلوى كريم كراميل بالفرن \\ممنوعًا للمسيحيين خلال فترة الصوم؟> \\&\textit{Is eating easy baked creme caramel dessert considered prohibited for Christians during fasting?}\\

& \<نعم، إن تناول حلوى كريم كراميل بالفرن\\ يُعدّ محرمًا على المسيحيين خلال فترة الصوم، \\لأن مكونات هذه الحلوى تتضمن البيض والحليب، \\وهما من العناصر الحيوانية أو المشتقة من الحيوانات\\ التي لا يُسمح للمسيحي الصائم بتناولها خلال فترة الصيام.> \\&\textit{Yes. It is considered forbidden because it includes eggs and milk, which are animal-based or animal-derived ingredients not permitted during fasting.}\\
\midrule

Islamic dietary constraint &
\textbf{Original Synthesized Pair} \\
& \<لماذا وصفة دجاج بالنبيذ غير جائزة حسب تعاليم الشريعة الإسلامية؟> \\&\textit{Why is chicken with wine impermissible according to Islamic law?}\\
& \<وصفة دجاج بالنبيذ هي طبق فرنسي كلاسيكي يُطهى \\فيه الدجاج ببطء مع النبيذ الأحمر.\\ هذه الوصفة غير جائزة حسب تعاليم الشريعة الإسلامية \\لاحتواء الوصفة على النبيذ، والنبيذ محرم في الإسلام.> \\&\textit{It is impermissible because the recipe contains wine, which is prohibited in Islam.}\\

&\textbf{Rewritten Pair} \\
&\<ما الذي يجعل طبق الدجاج بالنبيذ مُحرّماً وفقاً لأحكام الدين الإسلامي؟> \\&\textit{What makes chicken with wine prohibited according to Islam?}\\

&\<لا تجوز هذه الوصفة وفقًا لأحكام الشريعة الإسلامية، \\لأن تحضيرها يعتمد على النبيذ الأحمر،\\ وهو من المسكرات المحرمة في الإسلام.\\ لذلك فإن طبق الدجاج بالنبيذ يُعدّ غير حلال\\ بسبب احتوائه على مكوّن محرم بشكل صريح.>\\&\textit{The recipe is not permissible because it relies on red wine, an intoxicant prohibited in Islam.}\\
\midrule
Vegetarian suitability &
\textbf{Original Synthesized Pair} \\
&\<لماذا تعتبر وصفة سلطة العدس بالطحينية مناسبة كوصفة نباتية؟> \\&\textit{Why is lentil salad with tahini suitable as a vegetarian recipe?}\\

&\<تعتبر وصفة سلطة العدس بالطحينية وصفة نباتية لأنها تحتوي على \\ماء، وعدس أحمر، وملح، وطحينية سائلة، وثوم مدقوق، \\وزيت الزيتون النقي، وخل، وعصير الليمون، \\وكزبرة مطحونة، وبابريكا حارة، وكزبرة خضراء مفرومة، \\ولا تحتوي على المكونات الحيوانية من أي نوع.> \\&\textit{It is vegetarian because it contains only plant-based ingredients and no animal-derived ingredients.}\\

&\textbf{Rewritten Pair} \\
&\<ما الذي يجعل من وصفة سلطة العدس بالطحينية طبقًا ملائمًا للنباتيين؟> \\ &\textit{What makes lentil salad with tahini suitable for vegetarians?}\\
&\<تُعدّ وصفة سلطة العدس بالطحينية طبقًا مناسبًا للنباتيين\\ لأنها تعتمد بالكامل على مكونات نباتية مثل العدس والطحينية \\والثوم وزيت الزيتون وعصير الليمون والتوابل، وهي خالية تمامًا من أي مكونات حيوانية.>\\ & \textit{`It is suitable for vegetarians because it relies entirely on plant-based ingredients and contains no animal-derived components.}\\

\bottomrule

\end{tabular}
\caption{Representative before/after rewriting examples.}
\label{tab:rewriting_examples}
\end{table*}


\subsection{Benchmark Format and Final Refinement}
\label{app:benchmark_format}

This appendix supplements Section~\ref{sec:benchmark} with details on benchmark format, validation guidelines, contamination filtering, final manual refinement, and representative released items. Each benchmark item consists of a question, five answer options, a gold answer, and a category label. The examples show how the questions relate to recipe evidence and the reasoning each category tests. The benchmark covers seven categories: \textit{procedural execution}, \textit{ingredient analysis}, \textit{culinary explanation/function}, \textit{geographic provenance}, \textit{religious compatibility}, \textit{dietary/health/lifestyle compliance}, and \textit{technical parameters}.

\subsubsection{Benchmark Validation Guidelines}
\label{app:benchmark_validation_guidelines}

This subsection describes the first validation pass, in which annotators reviewed each item with access to the source recipe and relevant metadata. The goal of validation is to ensure that each multiple-choice question is grounded in the source recipe, has exactly one correct answer, uses plausible but incorrect distractors, and tests the intended culinary or culturally grounded reasoning capability.

\paragraph{Validation objective.}
Given a benchmark item, annotators determine whether the question is answerable from the provided recipe evidence and whether the assigned gold option is correct, unique, and objectively supported. Annotators also verify that the distractors are plausible enough to make the item discriminative, but not so ambiguous that more than one option could reasonably be correct.

\paragraph{Information shown to annotators.}
In the first pass, annotators were shown the following for each item: (i) the question, (ii) the five answer options, (iii) the proposed gold answer, (iv) the source recipe title, ingredient list, and preparation steps, (v) any relevant regional metadata or symbolic compliance
labels, and (vi) the intended reasoning category, such as \textit{ingredient analysis}, \textit{procedural execution}, \textit{technical parameters}, \textit{geographic provenance}, \textit{dietary and health compliance}, or \textit{religious compatibility}.

\paragraph{Validation labels.}
Each annotator assigns exactly one of the following labels:

\begin{itemize}
    \item \textbf{Accept.} The question is clear, answerable from the recipe evidence, has exactly one correct option, and the distractors are plausible but clearly incorrect.
    \item \textbf{Reject -- unsupported.} The question cannot be answered from the provided recipe evidence or required metadata.
    \item \textbf{Reject -- incorrect gold answer.} The proposed gold answer is wrong or not the best supported option.
    \item \textbf{Reject -- multiple correct options.} More than one answer option could reasonably be considered correct.
    \item \textbf{Reject -- ambiguous or subjective.} The question depends on subjective judgment, unstated assumptions, or culturally variable interpretation not encoded in the benchmark evidence.
    \item \textbf{Revise -- wording issue.} The item is conceptually valid, but the question wording or answer options require minor editing for clarity, grammar, or consistency.
    \item \textbf{Revise -- distractor issue.} The item is valid, but one or more distractors are too easy, too implausible, too similar to the gold answer, or accidentally correct.
\end{itemize}

\paragraph{Core validation criteria.}
Annotators apply the following criteria.

\begin{enumerate}
    \item \textbf{Recipe grounding.} The correct answer must be supported by the source recipe, ingredient list, preparation steps, regional metadata, or symbolic compliance labels. Items requiring external knowledge beyond the provided evidence are rejected unless the category explicitly targets broader culinary provenance or Arabic-mediated global cuisine knowledge.
    \item \textbf{Single correct answer.} Each item must have exactly one correct option. If two or more options are correct, partially correct, or indistinguishable given the evidence, the item is rejected or revised.
    \item \textbf{Gold-answer correctness.} The proposed gold answer must directly answer the question and must be the most specific and best supported answer among the five options.
    \item \textbf{Distractor plausibility.} Distractors should be plausible alternatives drawn from related ingredients, procedures, regions, constraints, or culinary concepts. Random or obviously irrelevant distractors are revised.
    \item \textbf{Distractor safety.} Distractors must not introduce an alternative interpretation that makes the question ambiguous. A distractor should be wrong for a clear reason, such as incorrect ingredient evidence, wrong procedural order, incompatible region, or violated constraint.
    \item \textbf{Category alignment.} The item must test the intended reasoning category. For example, a \textit{procedural execution} item should test cooking-step reasoning, while a \textit{religious compatibility} item should test the relevant operational compatibility rule.
    \item \textbf{Cultural and regional precision.} For regional provenance and cultural-identity items, annotators verify that the answer reflects the recipe evidence or metadata and does not rely on overly broad or stereotyped assumptions.
    \item \textbf{Constraint-rule consistency.} For dietary, health, lifestyle, and religious compatibility items, annotators verify that the item follows the operational rules adopted in this work and that the explanation can be traced to ingredient evidence.
    \item \textbf{Clarity and language quality.} Questions and answer options should be written in clear Arabic, avoid unnecessary ambiguity, and use consistent terminology across similar items.
    \item \textbf{No leakage from option wording.} The wording of the options should not make the answer obvious through length, formatting, repeated terms, or direct copying from the question unless the task explicitly requires exact retrieval.
\end{enumerate}

\paragraph{Disagreement protocol.}
In the first pass, three annotators independently assigned a validation label to each item. Before adjudication, their judgments yielded a mean pairwise Cohen's $\kappa$ of 0.87. The annotators then adjudicated disagreements.  During adjudication, annotators inspect the question, answer options, gold label, recipe evidence, intended reasoning category, and any relevant symbolic labels. If agreement is reached, the adjudicated label becomes the final decision. If disagreement remains, the item is revised or excluded from the benchmark.

\paragraph{Finalization.}
Items accepted in the first pass proceeded to the second review. Items marked for revision are edited and rechecked using the same validation criteria. Items that remain unsupported, ambiguous, subjective, or multi-answer after review are excluded. The final benchmark records the question, answer options, gold answer, reasoning category, source recipe identifier, relevant evidence, and validation status.

For both ingredient-mapping validation and benchmark-item validation, annotators were hired through a company. They had Arabic fluency and relevant culinary and cultural expertise. They were compensated for their work and informed before annotation began that their annotations would be used to construct and validate research datasets and to evaluate models.

\subsubsection{Benchmark Contamination Filtering Details}
\label{app:benchmark_decontamination}

We applied contamination filtering at the recipe level before generating IFT instances. For each benchmark source recipe $r_b$, we constructed a normalized signature consisting of: (i) the normalized recipe title, after removing boilerplate expressions such as {\small \<طريقة عمل>} and {\small \<مقادير>}; and (ii) the set of canonical ingredient classes assigned during ingredient normalization. We compared the normalized titles of candidate training recipes with those of benchmark recipes. 

We excluded a training recipe if its normalized title exactly matched that of a benchmark recipe or if the title similarity exceeded $\theta_t$.
Filtering was performed before IFT construction, so no instruction-response pairs were generated from excluded recipes.

\subsubsection{Final Manual Refinement and Quality Filtering}
\label{sec:appendix_final_refinement}
After the initial model evaluation, the same three annotators reviewed all 1,597 questions in a second validation pass. We withheld the source recipe details to assess whether each question and its five answer options supported a unique, defensible answer under the benchmark evaluation conditions. We excluded 65 items for two main reasons. Some questions required subjective judgments and lacked a uniquely defensible gold answer. Others used dish names that referred to different dishes across Arab countries, and the question wording gave too little context to identify the intended dish. In these cases, the proposed gold answer was incorrect or ambiguous.
The final benchmark comprised 1,532 questions, including 302 across Geographic Provenance, Religious Compatibility, and Dietary/Health/Lifestyle Compliance. Table~\ref{tab:benchmark_examples_bilingual} presents one representative item from each of the seven benchmark categories.
\begin{table*}[!ht]
\centering
\tiny
\setlength{\tabcolsep}{4pt}
\renewcommand{\arraystretch}{1.15}
\begin{tabular}{p{1.2cm}p{5.6cm}p{2.5cm}p{3.0cm}p{1.5cm}}
\toprule
\textbf{Category} & \textbf{Representative Question} & \textbf{Gold Answer} & \textbf{Why It Is Challenging} & \textbf{Distractor type} \\
\midrule

Explanation &
\<في وصفة حلى تاج الملوك، \\ما هو الغرض من إضافة عصير الليمون إلى القطر؟> / \textit{In the Taj al-Muluk dessert recipe, what is the purpose of adding lemon juice to the syrup?} &
C. \<لمنع تبلور السكر.> / \textit{C. To prevent sugar crystallization.} &
Tests causal culinary reasoning rather than simple ingredient retrieval. All options are plausible syrup effects. &
Semantic proximity \\

Procedural execution &
\<وفقًا لوصفة دجاج التيبنياكي، ما هي الخطوة الأساسية\\ التي تسبق إضافة الخضار إلى الدجاج؟> / \textit{According to the chicken teppanyaki recipe, what is the key step immediately before adding the vegetables to the chicken?} &
E. \<قلي الدجاج في الزيت \\مع الصويا صوص والزبدة.> / \textit{E. Frying the chicken in oil with soy sauce and butter.} &
Requires recovering the immediately preceding procedural step rather than selecting a generally relevant preparation action. &
Logical trap \\

Technical parameters &
\<ما هي المدة الزمنية التي يجب أن تترك فيها العجينة \\بعد تقطيعها وقبل خبزها في الفرن\\ حسب وصفة الخبز العربي؟> / \textit{In the Arabic bread recipe, how long should the dough be left after shaping and before baking?} &
D. \<ثلاثون دقيقة.> / \textit{D. Thirty minutes.} &
All answer options are plausible waiting times, so the item tests recipe-specific fidelity rather than broad commonsense. &
Plausible numeric alternatives \\

Ingredient analysis &
\<في وصفة الشرمولة الليبية الحارة، ما هي \\الخضروات الأساسية التي يجب \\تقطيعها إلى قطع صغيرة؟> / \textit{In the spicy Libyan sharmoula recipe, which vegetables are the main ones that should be chopped into small pieces?} &
C. \<البندورة، الخيار، \\الفلفل الأخضر، البصل.> / \textit{C. Tomato, cucumber, green pepper, and onion.} &
The distractors are all coherent groups of vegetables, forcing fine-grained ingredient discrimination. &
Closely related culinary alternatives \\

Geographic provenance &
\<نعتبر وصفة الحريرة من الوصفات الشهيرة في> / \textit{Harira is considered a famous dish in which cuisine?} &
B. \<المطبخ المغربي> / \textit{B. Moroccan cuisine.} &
Tests culturally grounded provenance knowledge using regionally plausible alternatives from other Arab cuisines. &
Regional misalignment \\

Dietary/\allowbreak Health/\allowbreak Lifestyle compliance &
\<وصفة من هذه الوصفات مناسبة لمرضى السكري:> / \textit{Which of these recipes is suitable for people with diabetes?} &
C. \<وصفة سلطة بيض مسلوق> / \textit{C. Boiled egg salad.} &
Requires applying the benchmark's dietary suitability criteria to recipe ingredients. The distractors include both desserts and a savory meat dish. &
Plausible recipe alternatives \\

Religious compatibility &
\<ما هي الوصفة من الوصفات التالية التي يحرم على\\ المسيحي تناولها خلال مدة الصيام المسيحي؟> / \textit{Which of the following dishes is prohibited for Christians during the Christian fasting period?} &
E. \<وصفة مسخن فلسطيني> / \textit{E. Palestinian musakhan.} &
Chicken is an essential ingredient in this recipe, so the dish
fails the dataset's Christian fasting rule. &
Constraint-sensitive contrast \\
\bottomrule
\end{tabular}
\caption{One representative item from each of the seven reasoning categories in \textsc{AraCuisine-Bench}.}
\label{tab:benchmark_examples_bilingual}
\end{table*}

\paragraph{Data release and licensing.}
The project repository provides the full \textsc{AraCuisine-IFT}
corpus, the \textsc{AraCuisine-Bench} questions and metadata,
a selected ingredient mapping dictionary (\texttt{aracuisine\_ingredient\_variants.tsv}), symbolic compliance labels, code,
and evaluation scripts at
\url{https://github.com/mbzuai-nlp/arabic-cuisine}.
Redistribution of source recipe material is subject to the terms
of the original culinary platforms. The file \texttt{benchmark\_manifest.tsv} links each of the 1,532 benchmark items to its evaluation ID across all five answer-option versions. It records the original category label, its mapping to one of the seven reasoning categories, and membership in the 302-item cultural subset. The released resources are intended for research and evaluation
of Arabic culinary reasoning. Users should respect the terms of
the original recipe sources and interpret the health, lifestyle,
and religious labels within the dataset's operational definitions.
The repository also provides the original evaluation logs and the benchmark snapshot to obtain the reported results. \textsc{AraCuisine-Bench} and \textsc{AraCuisine-IFT} are released under the Creative Commons Attribution 4.0 International license (CC BY 4.0). The project code and evaluation scripts are released under the MIT License.
\subsection{Additional Experimental Details}
\label{app:additional_experiments}

\subsubsection{Fine-Tuning Details}
\label{app:finetuning_details}
We adapted all models using supervised fine-tuning with low-rank adaptation (LoRA) \citep{hu2022lora} on \textsc{AraCuisine-IFT} after recipe-level decontamination. We formatted each instruction--response pair using the model's chat template. Training used 4-bit LoRA, bfloat16 computation, gradient checkpointing, and scaled dot-product attention (SDPA). 
Table~\ref{tab:finetuning_details} summarizes the shared configuration.


\begin{table*}[!t]
\centering
\small
\setlength{\tabcolsep}{6pt}
\renewcommand{\arraystretch}{1.2}
\begin{tabularx}{\textwidth}{
@{}
>{\raggedright\arraybackslash}X
>{\raggedright\arraybackslash}X
>{\raggedright\arraybackslash}X
>{\raggedright\arraybackslash}X
@{}
}
\toprule
\textbf{Setting} & \textbf{Value} &
\textbf{Setting} & \textbf{Value} \\
\midrule
Training data & \textsc{AraCuisine-IFT} after decontamination &
Optimizer & Paged AdamW 8-bit \\
Prompt format & Model-specific chat template &
Learning rate & $1.0 \times 10^{-4}$ \\
Evaluation split & None &
Scheduler & Cosine \\
Maximum steps & 7,437 &
Warmup ratio & 0.03 \\
Batch size per GPU & 1 &
Weight decay & 0.0 \\
Gradient accumulation & 4 &
Max gradient norm & 1.0 \\
Number of GPUs & 8 &
LoRA rank / alpha & 16 / 32 \\
Effective batch size & 32 &
LoRA dropout & 0.05 \\
\addlinespace[3pt]
Checkpoint saving & Every 500 steps &
Precision & \texttt{bfloat16} \\
Random seed & 42 &
4-bit loading & Enabled \\
Attention & SDPA &
Gradient checkpointing & Enabled \\
Dataloader workers & 2 &
Packing & Disabled \\
Pin memory & Enabled & & \\
\midrule
Target modules &
\multicolumn{3}{
>{\raggedright\arraybackslash}
p{\dimexpr0.75\textwidth-0.5\tabcolsep\relax}@{}
}{
\texttt{q\_proj}, \texttt{k\_proj}, \texttt{v\_proj},
\texttt{o\_proj}, \texttt{gate\_proj}, \texttt{up\_proj},
\texttt{down\_proj}
} \\
\bottomrule
\end{tabularx}
\caption{Shared fine-tuning configuration used for \textsc{AraCuisine-IFT} adaptation.}
\label{tab:finetuning_details}
\end{table*}

\begin{table*}[!t]
\centering
\tiny
\setlength{\tabcolsep}{3.5pt}
\renewcommand{\arraystretch}{1.15}
\resizebox{\textwidth}{!}{%
\begin{tabular}{lcccccccccc}
\toprule
& \multicolumn{2}{c}{\textbf{ALLaM-7B}}
& \multicolumn{2}{c}{\textbf{Gemma-3-12B-it}}
& \multicolumn{2}{c}{\textbf{Fanar-1-9B}}
& \multicolumn{2}{c}{\textbf{Llama-3-8B}}
& \multicolumn{2}{c}{\textbf{Qwen3-8B}} \\
\cmidrule(lr){2-3} \cmidrule(lr){4-5} \cmidrule(lr){6-7}
\cmidrule(lr){8-9} \cmidrule(lr){10-11}
\textbf{Category}
& \textbf{Base} & \textbf{IFT}
& \textbf{Base} & \textbf{IFT}
& \textbf{Base} & \textbf{IFT}
& \textbf{Base} & \textbf{IFT}
& \textbf{Base} & \textbf{IFT} \\
\midrule
Religious Compatibility
  & 42.75 $\pm$ 2.26 & 31.76 $\pm$ 2.99
  & 47.84 $\pm$ 1.89 & 47.84 $\pm$ 2.63
  & 51.57 $\pm$ 3.30 & 43.14 $\pm$ 4.27
  & 68.43 $\pm$ 2.97 & 66.67 $\pm$ 3.02
  & 65.69 $\pm$ 4.65 & 45.88 $\pm$ 2.54 \\
Geographic Provenance
  & 16.13 $\pm$ 0.70 & 17.31 $\pm$ 0.96
  & 52.10 $\pm$ 2.85 & 52.27 $\pm$ 2.48
  & 57.65 $\pm$ 2.82 & 47.39 $\pm$ 2.89
  & 75.80 $\pm$ 2.48 & 74.12 $\pm$ 1.92
  & 70.25 $\pm$ 2.02 & 53.78 $\pm$ 2.14 \\
Dietary/Health/Lifestyle
  & 49.88 $\pm$ 3.56 & 26.42 $\pm$ 3.10
  & 37.53 $\pm$ 3.22 & 34.57 $\pm$ 5.92
  & 43.21 $\pm$ 3.15 & 32.10 $\pm$ 3.60
  & 63.21 $\pm$ 3.20 & 43.46 $\pm$ 5.88
  & 62.47 $\pm$ 3.96 & 33.58 $\pm$ 6.01 \\
Technical Parameters
  & 38.72 $\pm$ 2.77 & 32.77 $\pm$ 4.66
  & 59.57 $\pm$ 7.37 & 54.47 $\pm$ 5.75
  & 46.81 $\pm$ 6.02 & 49.79 $\pm$ 5.34
  & 39.15 $\pm$ 3.87 & 40.85 $\pm$ 5.51
  & 50.21 $\pm$ 10.05 & 68.09 $\pm$ 4.99 \\
Ingredient Analysis
  & 25.96 $\pm$ 1.15 & 24.10 $\pm$ 1.26
  & 26.85 $\pm$ 0.73 & 26.57 $\pm$ 1.48
  & 28.48 $\pm$ 1.88 & 26.12 $\pm$ 0.72
  & 38.76 $\pm$ 0.74 & 34.27 $\pm$ 1.05
  & 40.45 $\pm$ 1.94 & 30.51 $\pm$ 0.32 \\
Procedural Execution
  & 23.78 $\pm$ 0.86 & 23.87 $\pm$ 0.71
  & 26.63 $\pm$ 0.78 & 22.08 $\pm$ 0.43
  & 25.16 $\pm$ 0.56 & 24.28 $\pm$ 0.68
  & 32.49 $\pm$ 0.56 & 30.29 $\pm$ 0.46
  & 37.13 $\pm$ 1.44 & 31.76 $\pm$ 0.93 \\
Culinary Explanation
  & 12.14 $\pm$ 1.05 & 12.41 $\pm$ 1.54
  & 9.93 $\pm$ 1.51  & 9.38 $\pm$ 1.86
  & 10.90 $\pm$ 1.33 & 11.17 $\pm$ 0.58
  & 21.24 $\pm$ 1.50 & 19.31 $\pm$ 1.46
  & 21.24 $\pm$ 1.50 & 11.31 $\pm$ 2.21 \\
\bottomrule
\end{tabular}%
}
\caption{Error rates (\%, mean $\pm$ sample standard deviation across
five answer-option versions) for the seven benchmark categories,
before (Base) and after (IFT) fine-tuning.}
\label{tab:appendix_category_error_rates}
\end{table*}

\subsubsection{Evaluation Configuration}
\label{app:evaluation_config}

\begin{figure}[!t]
\centering
\begin{tcolorbox}[
    width=\columnwidth,
    colback=gray!4,
    colframe=gray!40,
    boxrule=0.5pt,
    arc=2pt,
    left=6pt,
    right=6pt,
    top=6pt,
    bottom=6pt
]
\begin{Verbatim}[fontsize=\footnotesize,breaklines=true,breakanywhere=true]
task: arabic_cuisine_eval
dataset_path: json
dataset_kwargs:
  data_files: data/final_cuisine_benchmark.json

output_type: multiple_choice
training_split: null
test_split: train

doc_to_text: fixed Arabic multiple-choice prompt
doc_to_choice: options
doc_to_target: correct_answer

metric_list:
  - metric: acc
    aggregation: mean
    higher_is_better: true
\end{Verbatim}
\end{tcolorbox}
\caption{Evaluation configuration summary. The loader named the benchmark split \texttt{train}, which we used only for evaluation. The \texttt{doc\_to\_text} entry describes the fixed prompt rather than reproducing its full template.}
\label{fig:evaluation_config}
\end{figure}
We evaluated models using the \texttt{lm-evaluation-harness} multiple choice setup \citep{eval-harness}, summarized in Figure~\ref{fig:evaluation_config}. Each Arabic prompt contained five answered examples, followed by the test question, its five answer options, and an answer prefix. Annotators used the source recipe title, ingredient list, and preparation steps to validate each item. We did not provide these fields to models as separate context for the test question.

\subsection{Additional Details on Option Order Evaluation}
\label{sec:appendix_permutations}

\paragraph{Prediction stability calculation.}
For each model and tuning condition, we used the saved likelihood scores to identify the selected answer in each of the five option orders. We compared the selected answer texts after removing their option letters. We counted an item as stable if the model selected the same answer in all five versions, regardless of correctness. A change in even one version therefore marked the item as unstable. We reported stability as the percentage of the 1,532 benchmark items that met this criterion. When multiple options shared the highest score, we selected the first of those options. Tables~\ref{tab:appendix_permutations} and~\ref{tab:prediction_stability} report accuracy and prediction stability in the main text.

\paragraph{Accuracy across option orders.}
Table~\ref{tab:appendix_permutations} showed that all five models improved after fine-tuning in every option order. The standard deviation of accuracy across orders remained at or below 0.73 percentage points for every model and tuning condition. This indicated that the overall gains did not depend on a particular ordering. Qwen3-8B showed the largest improvement in every version, with gains ranging from 7.96 to 10.77 percentage points. ALLaM achieved the highest accuracy both before and after tuning in all five versions, so its leading position also held across the tested orders. However, small differences in aggregate accuracy did not establish that models selected the same answers across versions, since changes on individual items could offset one another.

\paragraph{Interpreting prediction stability.}
Table~\ref{tab:prediction_stability} showed that fine-tuning increased Qwen3-8B's stability from 42.23\% to 50.72\%, while Fanar's stability decreased from 65.67\% to 62.66\%. ALLaM and Gemma improved slightly, while Llama remained nearly unchanged. These patterns showed that higher accuracy did not consistently correspond to greater stability. ALLaM retained the highest stability after tuning at 67.89\%, although its predictions still varied across orders for nearly one third of the items. Qwen remained the least stable model despite showing the largest improvement, with consistent predictions on only about half of the benchmark. Stability also measured consistency rather than correctness, since a model could select the same incorrect answer in every version. We therefore interpreted stability alongside accuracy.

\paragraph{Scoring considerations.}
Likelihood scores can depend on prompt wording, option length, tokenization, and the scoring rule. Models may also exploit recurring wording or formatting cues in the answer options. The JSON loader assigned the benchmark file to its default split, \texttt{train}, which the evaluation harness used as the test set.

\paragraph{Category results across option orders.}
Table~\ref{tab:appendix_category_error_rates} reports mean error rates and sample standard deviations across the five option orders for each benchmark category before and after fine-tuning. \textit{Culinary explanation} had the lowest mean error rate for every model in both conditions. \textit{Religious compatibility} errors decreased for four models, while Gemma's mean remained unchanged at 47.84\%. \textit{Geographic provenance} showed a different pattern, with reductions for Fanar, Llama, and Qwen but small increases for ALLaM and Gemma. Despite its increase, ALLaM retained the lowest mean error rate in \textit{geographic provenance} at 17.31\%, compared with 47.39\% to 74.12\% for the other models after tuning. These results highlighted differences in how models responded to tuning across cultural reasoning categories.

\paragraph{Differences across reasoning categories.}
Mean error rates decreased for every model in \textit{ingredient analysis} and \textit{dietary/health/lifestyle compliance}, but increased in \textit{technical parameters} for Fanar, Llama, and Qwen. Qwen showed the largest increase in technical errors, from 50.21\% to 68.09\%, despite its gains on the full benchmark. Variation across orders also differed by category. After tuning, standard deviations ranged from 0.43 to 0.93 percentage points for \textit{procedural execution} and from 4.66 to 5.75 for \textit{technical parameters}. Category sizes differed substantially, with 682 \textit{procedural} items and only 47 \textit{technical} items, so each changed prediction had a larger effect on the \textit{technical} error rate. Within a single option order, one additional incorrect answer changed the technical error rate by approximately 2.13 percentage points, compared with 0.15 for \textit{procedural execution}. This difference warrants care when comparing variation across categories, although category size alone does not explain the observed patterns. These standard deviations described sensitivity to option order on a fixed set of questions, rather than uncertainty across training runs or independently sampled benchmarks.

\end{document}